%% file: main.tex
\pdfoutput=1
\documentclass[11pt]{article}

\PassOptionsToPackage{hyphens}{url}  %
\usepackage[preprint]{acl}

\usepackage{times}
\usepackage{latexsym}
\usepackage[T1]{fontenc}
\usepackage[utf8]{inputenc}
\usepackage{microtype}
\usepackage{inconsolata}
\usepackage{graphicx}
\usepackage{tikz}                    %
\usepackage{subcaption}
\usepackage{booktabs}
\usepackage{multirow}
\usepackage{enumitem}
\usepackage{amsmath}
\usepackage{amssymb}
\usepackage{algorithm}
\usepackage[noend]{algpseudocode}
\usepackage[capitalize,noabbrev]{cleveref}

\newcommand{\method}{S1Skills}

\title{\method{}: Selecting Agent Skills with LLM-Judge Accuracy \\ at Retrieval Speed}

\input{authors}

\begin{document}
\maketitle

\input{sections/abstract}
\input{sections/intro}
\input{sections/related}
\input{sections/prelim}
\input{sections/method}
\input{sections/experiments}
\input{sections/conclusion}
\input{sections/statements}

\bibliography{references}

\appendix
\crefalias{section}{appendix}  %
\twocolumn[{\centering\Large\bfseries Appendix\par\vspace{1.5em}}]
\input{sections/appendix}

\end{document}

%% file: authors.tex
\author{
  \textbf{Lang Lin\textsuperscript{1}},
  \textbf{Yang Zhao\textsuperscript{1}},
  \textbf{Xinyang Liu\textsuperscript{1}},
  \textbf{Chengzhong Wang\textsuperscript{2}},
  \textbf{Tianyu Chen\textsuperscript{1}},
  \textbf{Mingyuan Zhou\textsuperscript{1}}
\\
\\
  \textsuperscript{1}The University of Texas at Austin,
  \textsuperscript{2}Virginia Tech
\\
  \small{
    \textbf{Correspondence:} \href{mailto:mingyuan.zhou@mccombs.utexas.edu}{mingyuan.zhou@mccombs.utexas.edu}
  }
}

%% file: sections/abstract.tex
\begin{abstract}
LLM agents load skills, which package instructions and scripts, and must choose them from shared libraries.
Real libraries, built from many sources, are noisy: they bury a task's skills among overlapping, generic, and
near-duplicate ones.
Today the agent chooses by itself, but in a sprawling library (e.g., 10,000 skills) the skills' names and
descriptions no longer fit in its context, so it must search, and its search often misses the skills the task needs.
We propose \method{}, in which a fast System-I model reads candidates outside the agent's context and hands over the
skills a task needs, while the agent, as System II, only executes.
On SkillsBench's 87 tasks with a 10,000-skill library drawn mostly from public sources, \method{} with the System-I
model Jev chooses as accurately as an LLM judge but 31$\times$ faster, matches a trained retriever at 1.4$\times$ its
speed, and beats BM25 by 15 points.
When it also decides how many skills to hand over, it achieves a comparable hit rate with BM25, with only about a
third of the skill tokens.
In end-to-end tests with one skill per task, the agent earns 18\% and 23\% more reward on two agent
models than with its own search, and 13\% more when \method{} decides how many skills to hand over.
Open-weight System-I models nearly match its accuracy and beat a trained retriever end to end.
\end{abstract}

%% file: sections/intro.tex
\section{Introduction}
\label{sec:intro}

\begin{figure*}[t]
\centering
\input{figures/fig1_front}
\caption{\textbf{Reading the candidates tells a task's skill from its look-alikes, and System~I reads them at the
speed of retrieval.} (a) When the agent chooses, the names and descriptions of all installed skills fill its context, and it opens a
look-alike that cannot run here. System~I chooses outside that context, reading the candidates with typed questions, and
the agent's context holds only the skill that passes. (b) On SkillsBench with 10,000 skills, \method{} with Jev picks
a correct skill first for 74.7\% of the tasks in 0.43~s with its query encoder on an A100 GPU, 31$\times$ faster than
an LLM judge of equal accuracy (13~s) and 1.4$\times$ faster than SkillRouter (71.3\%, 0.59~s on a GPU). BM25 takes
6~ms but is correct for only 59.8\%.}
\label{fig:front}
\end{figure*}
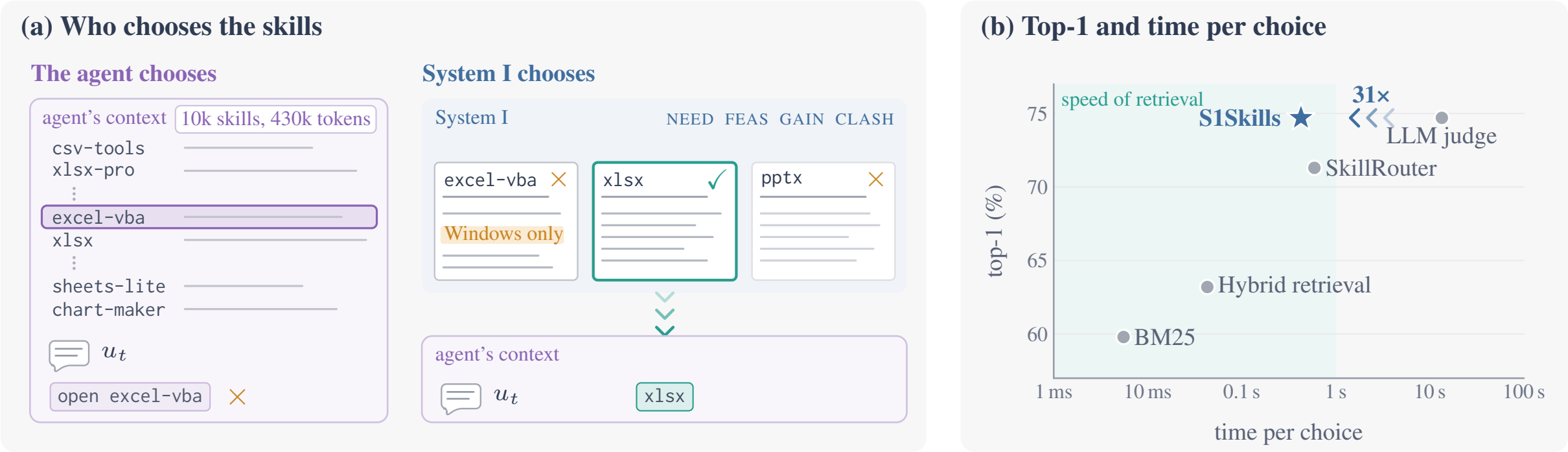

LLM agents increasingly rely on skills, folders of instructions, scripts, and resources that an agent loads when a
task calls for them \citep{anthropic2025skills}.
When each task comes with the skills curated for it, as in SkillsBench, the average pass rate of agents rises from
33.9\% to 50.5\% \citep{li2026skillsbench}.
In practice, however, the agent must choose its skills from large shared libraries, and public repositories already
host more than two million skills \citep{zhu2026latentreuse}.
Current frameworks leave this choice to the agent itself, which sees the names and descriptions of all installed
skills in its context and opens those that seem relevant \citep{anthropic2025skills}.

This choice is hard because real skill libraries are noisy.
Built by many authors from many sources, they hold overlapping, generic, and near-duplicate versions of the same
capability.
In an analysis of 137,470 public skills, 66.8\% belong to clone pairs, and 67\% of the skills in same-name clone families
are superseded by a more complete variant \citep{zhu2026latentreuse}.
A task's skill must therefore be found among its look-alikes.
Benchmarks avoid this choice by handing each task its curated skills \citep{li2026skillsbench}.
We instead evaluate it in a library that keeps the noise, where 31 of the 209 SkillsBench skills have same-name
public versions and only each task's own skills count as correct.

Noisy libraries expose a weakness of current frameworks, in which the agent that executes a task also chooses its
skills.
We call this arrangement \emph{selection--execution coupling}, and it fails in two ways.
First, the catalog grows to a prohibitive length, since 10,000 skills already take about 430,000 tokens.
Second, even a catalog that fits misleads the agent, which loads only 27.4\% of the relevant skills, down from 73.6\%,
once 1,000 irrelevant skills are installed \citep{liu2026lost}.
Moving the choice out of the agent, however, forces a trade-off between depth and speed.
Retrievers answer within a second but rank by similarity, and look-alikes are similar by nature
\citep{zheng2026skillrouter}.
LLM selectors read the candidates but take 8 to 41 seconds per choice \citep{liu2026lost}.
This raises the question: \emph{can a selector read the candidates like an LLM judge, at the speed of retrieval, and
choose the skills a task needs from a noisy library outside the agent's context?}

The answer is yes, because choosing a skill and executing a task call for different kinds of computation.
Choosing comes down to small typed judgments, such as whether a candidate serves the task and which of two look-alikes
fits.
These judgments depend on the skill's text, where look-alikes differ, but require no generated text.
\emph{System\nobreakdash-I models}, named after the fast System~I of dual-process theory
\citep{kahneman2011thinking}, make exactly such judgments, returning a probability for each option of a typed question
in one forward pass \citep{typesafe2026jev,onejev,chen2026system1arena,lin2026s1arenamm}.
Executing, by contrast, takes multi-step reasoning and tool use, the work of a generative System~II.
System\nobreakdash-I models already take over decisions from System~II
\citep[e.g.,][]{barbosa2026pentest,demir2026commit} and choose the evidence that System~II answers from
\citep{wang2026loopseek}.

We therefore propose \method{}, in which System~I chooses the skills and the agent uses them (\cref{fig:front}).
When a skill is installed, System~I profiles it with typed judgments and records its relations to similar skills,
such as substitutes and conflicts.
For each task, System~I retrieves candidates by hybrid search and reads the beginning of each, in parallel batches,
to judge whether the task needs it, whether its prerequisites hold, and what it adds.
It hands over the candidates that pass, in retrieval order and within a budget, skipping any that would substitute for
or conflict with a skill already chosen.
During execution, it may add a skill when the agent starts a subgoal, writes a file, or fails a step.
The agent receives neither the catalog nor a search tool and only executes.
Since System~I reads a fixed number of candidates, its time per choice does not grow with the library.

We evaluate \method{} on the 87 tasks of SkillsBench with our 10,000-skill library, using Jev \citep{typesafe2026jev}
as System~I and the open-weight Kev-27B \citep{palmer2026kev27b} and d3 \citep{vllmsr2026d3} in its place.
With Jev, \method{} reads the candidates like an LLM judge at the speed of retrieval, choosing as accurately as the
judge but 31$\times$ faster.
It matches a retriever trained for skill routing \citep{zheng2026skillrouter} while choosing 1.4$\times$ faster, and
it beats BM25 by 15 points.
When it also decides how many skills to hand over, it achieves a hit rate comparable to BM25's with only a third of
the tokens, since it hands over far fewer unrelated skills.
In end-to-end tests with one skill per task, two agent models earn 18\% and 23\% more reward with
\method{} than when they search the library themselves, and in tests covering six agent models, \method{} also
outperforms BM25's choice on all six and SkillRouter's on five.
When \method{} also decides how many skills to hand over, the agent earns 13\% more than when it searches the library
itself.
The gains also hold without Jev, as the open-weight models are nearly as accurate and, end to end, beat the trained
retriever's choice.

Our contributions are as follows.
\begin{itemize}[leftmargin=*,itemsep=0pt,topsep=2pt]
  \item \textbf{Skill selection from noisy libraries.}
  We evaluate skill selection in a 10,000-skill library with natural look-alikes, measuring both accuracy and the
  agent's reward, with one skill per task and with as many as the selector accepts.
  \item \textbf{System~I chooses, the agent executes.}
  We propose \method{}, which removes selection--execution coupling by moving the choice of skills to a
  System\nobreakdash-I model outside the agent's context, before and during execution.
  \item \textbf{Judgment-level accuracy at retrieval-level speed.}
  \method{} matches an LLM judge in accuracy at 31$\times$ its speed and a trained skill retriever at 1.4$\times$ its
  speed, without custom models or any training.
  It also raises the agent's reward over its own search and works with open-weight System\nobreakdash-I models.
\end{itemize}

%% file: figures/fig1_front.tex
\definecolor{fgInk}{HTML}{2F3B52}%
\definecolor{fgMute}{HTML}{767F91}%
\definecolor{fgBlue}{HTML}{3F6E9E}%
\definecolor{fgViolet}{HTML}{8A63B5}%
\definecolor{fgTeal}{HTML}{2A9D8F}%
\definecolor{fgAmber}{HTML}{E9A23B}%
\definecolor{fgAmberD}{HTML}{C98420}%
\providecommand{\fgChev}[4]{%
  \begin{scope}[shift={(#1,#2)}, rotate=#4]%
    \foreach \i/\o in {0/35, 1/65, 2/100}%
      \draw[#3!\o, line width=0.85pt, line cap=round, line join=round]%
        ({-0.22+0.175*\i},0.085) -- ++(0.085,-0.085) -- ++(-0.085,-0.085);%
  \end{scope}}%
\newcommand{\fgMsg}[2]{%
  \begin{scope}[shift={(#1,#2)}]%
    \draw[fill=white, draw=fgInk!45, line width=0.45pt, rounded corners=1.4pt]%
      (0.07,0) -- (0.04,-0.08) -- (0.16,0) -- (0.4,0) -- (0.4,0.25) -- (0,0.25) -- (0,0) -- cycle;%
    \foreach \y/\b in {0.17/0.33, 0.1/0.28} \draw[fgMute!80, line width=0.5pt] (0.06,\y) -- (\b,\y);%
  \end{scope}}%
\newcommand{\fgStar}[4]{%
  \filldraw[fill=#4, draw=white, line width=0.5pt, line join=round] (#1,#2) +(90:#3) -- +(126:0.4*#3)%
    -- +(162:#3) -- +(198:0.4*#3) -- +(234:#3) -- +(270:0.4*#3) -- +(306:#3) -- +(342:0.4*#3) -- +(18:#3)%
    -- +(54:0.4*#3) -- cycle;}%
\newcommand{\fgDoc}[6]{%
  \begin{scope}[shift={(#1,#2)}]%
    \draw[#3, rounded corners=1.3pt] (0,0) rectangle (1.85,1.24);%
    \node[anchor=west, inner sep=0pt, font=\fontsize{6}{7.2}\selectfont\ttfamily] at (0.1,1.07) {#4};%
    \node[anchor=east, inner sep=0pt, font=\fontsize{8}{9}\selectfont] at (1.76,1.07) {#5};%
    \draw[fgInk!45, line width=0.6pt] (0.1,0.88) -- (1.5,0.88);%
    #6%
  \end{scope}}%
\newcommand{\fgDocS}[6]{%
  \begin{scope}[shift={(#1,#2)}]%
    \draw[#3, rounded corners=1.3pt] (0,0) rectangle (1.46,1.2);%
    \node[anchor=west, inner sep=0pt, font=\fontsize{6}{7.2}\selectfont\ttfamily] at (0.09,1.03) {#4};%
    \node[anchor=east, inner sep=0pt, font=\fontsize{8}{9}\selectfont] at (1.39,1.03) {#5};%
    \draw[fgInk!45, line width=0.6pt] (0.09,0.85) -- (1.16,0.85);%
    #6%
  \end{scope}}%
\newcommand{\fgBodyA}{\foreach \y/\b in {0.7/1.66, 0.58/1.4, 0.46/1.58, 0.34/1.2, 0.22/1.5}%
  \draw[fgMute!55, line width=0.6pt] (0.1,\y) -- (\b,\y);}%
\newcommand{\fgBodyB}{\foreach \y/\b in {0.7/1.62, 0.58/1.3} \draw[fgMute!55, line width=0.6pt] (0.1,\y) -- (\b,\y);%
  \fill[fgAmber!22, rounded corners=0.8pt] (0.06,0.29) rectangle (1.32,0.47);%
  \node[anchor=west, inner sep=0pt, font=\fontsize{6}{7.2}\selectfont, text=fgAmberD] at (0.11,0.38) {Windows only};%
  \draw[fgMute!55, line width=0.6pt] (0.1,0.17) -- (1.45,0.17);}%
\begin{tikzpicture}[x=1cm, y=1cm, font=\fontsize{7}{8.4}\selectfont, text=fgInk, line cap=round,
  title/.style={anchor=base west, inner sep=0pt, font=\fontsize{8}{9.6}\selectfont\bfseries},
  label/.style={anchor=west, inner sep=0pt},
  small/.style={font=\fontsize{6}{7.2}\selectfont, inner sep=0pt},
  box/.style={rounded corners=1.3pt, line width=0.4pt, inner xsep=2.2pt, inner ysep=1.1pt, text height=4.5pt,
    text depth=1.4pt},
  chip/.style={box, draw=fgInk!28, fill=white, font=\fontsize{6}{7.2}\selectfont\ttfamily, text=fgInk!90},
  chipT/.style={chip, draw=fgTeal, fill=fgTeal!16},
  act/.style={box, draw=fgViolet!45, fill=fgViolet!13, font=\fontsize{6}{7.2}\selectfont\ttfamily, text=fgInk!85},
  tick/.style={font=\fontsize{6}{7.2}\selectfont, text=fgInk!70, inner sep=1.5pt},
  doc/.style={fill=white, draw=fgInk!30, line width=0.45pt},
  docT/.style={fill=white, draw=fgTeal, line width=0.8pt},
  docV/.style={fill=white, draw=fgViolet, line width=0.8pt},
  docF/.style={fill=white, draw=fgInk!16, line width=0.45pt},
  chipV/.style={chip, draw=fgViolet, line width=0.7pt},
  body/.style={fgMute!55, line width=0.6pt},
]

\fill[fgInk!4, rounded corners=4pt] (0,0) rectangle (9.45,4.6);
\node[title] at (0.2,4.25) {(a) Who chooses the skills};
\node[label, font=\fontsize{7}{8.4}\selectfont\bfseries, text=fgViolet] at (0.3,3.84) {The agent chooses};
\node[label, font=\fontsize{7}{8.4}\selectfont\bfseries, text=fgBlue] at (4.3,3.84) {System~I chooses};
\draw[fill=fgViolet!6, draw=fgViolet!40, line width=0.5pt, rounded corners=3pt] (0.3,0.3) rectangle (3.95,3.6);
\node[label, small, text=fgViolet] at (0.42,3.39) {agent's context};
\node[anchor=east, inner sep=1.5pt, rounded corners=1.5pt, fill=white, draw=fgViolet!40, line width=0.4pt,
  font=\fontsize{6}{7.2}\selectfont, text=fgViolet] at (3.84,3.39) {10k skills, 430k tokens};
\fill[fgViolet!20, rounded corners=1.5pt] (0.42,2.28) rectangle (3.84,2.51);
\draw[fgViolet, line width=0.6pt, rounded corners=1.5pt] (0.42,2.28) rectangle (3.84,2.51);
\foreach \y/\n/\b in {3.1/csv-tools/1.3, 2.865/xlsx-pro/1.75, 2.395/excel-vba/1.6, 2.16/xlsx/1.85,
    1.69/sheets-lite/1.2, 1.455/chart-maker/1.55} {
  \node[anchor=west, inner sep=0pt, font=\fontsize{6}{7.2}\selectfont\ttfamily, text=fgInk!90] at (0.52,\y) {\n};
  \draw[fgInk!30, line width=0.6pt] (1.88,\y) -- ++(\b,0);}
\foreach \y in {2.63, 1.925}
  \foreach \d in {-0.055, 0, 0.055} \fill[fgInk!40] (0.75,\y+\d) circle (0.45pt);
\fgMsg{0.5}{0.88}
\node[label] at (1.02,1.0) {$u_t$};
\node[act, anchor=west] (open) at (0.5,0.56) {open excel-vba};
\node[anchor=west, inner sep=0pt, text=fgAmberD, font=\fontsize{9}{10}\selectfont] at ([xshift=0.14cm]open.east)
  {$\times$};
\fill[fgBlue!8, rounded corners=3pt] (4.3,1.62) rectangle (9.25,3.6);
\node[label, small, text=fgBlue] at (4.43,3.39) {System~I};
\node[anchor=east, inner sep=0pt, font=\fontsize{6}{7.2}\selectfont, text=fgBlue] at (9.13,3.39)
  {\textsc{need}\enspace\textsc{feas}\enspace\textsc{gain}\enspace\textsc{clash}};
\fgDocS{4.43}{1.75}{doc}{excel-vba}{{\color{fgAmberD}$\times$}}{%
  \draw[body] (0.09,0.68) -- (1.28,0.68);
  \fill[fgAmber!22, rounded corners=0.8pt] (0.06,0.37) rectangle (1.32,0.55);
  \node[anchor=west, inner sep=0pt, font=\fontsize{6}{7.2}\selectfont, text=fgAmberD] at (0.09,0.46) {Windows only};
  \draw[body] (0.09,0.25) -- (1.06,0.25);
  \draw[body] (0.09,0.13) -- (1.2,0.13);}
\fgDocS{6.05}{1.75}{docT}{xlsx}{{\color{fgTeal}\checkmark}}{%
  \foreach \y/\b in {0.68/1.3, 0.56/1.04, 0.44/1.22, 0.32/0.92, 0.2/1.16} \draw[body] (0.09,\y) -- (\b,\y);}
\fgDocS{7.67}{1.75}{docF}{pptx}{{\color{fgAmberD}$\times$}}{%
  \foreach \y/\b in {0.68/1.2, 0.56/1.3, 0.44/0.98, 0.32/1.24, 0.2/1.06} \draw[fgMute!35, line width=0.6pt]
    (0.09,\y) -- (\b,\y);}
\fgChev{6.78}{1.4}{fgTeal}{-90}
\draw[fill=fgViolet!6, draw=fgViolet!40, line width=0.5pt, rounded corners=3pt] (4.3,0.3) rectangle (9.25,1.18);
\node[label, small, text=fgViolet] at (4.43,0.98) {agent's context};
\fgMsg{4.5}{0.44}
\node[label] at (5.02,0.56) {$u_t$};
\node[chipT] at (6.78,0.56) {xlsx};

\fill[fgInk!4, rounded corners=4pt] (9.8,0) rectangle (16,4.6);
\node[title] at (10.0,4.25) {(b) Top-1 and time per choice};
\fill[fgTeal!9] (10.75,0.75) rectangle (13.63,3.75);
\foreach \y in {1.2, 1.95, 2.7, 3.45} \draw[fgInk!10, line width=0.4pt] (10.75,\y) -- (15.55,\y);
\draw[fgInk!50, line width=0.5pt] (10.75,3.75) -- (10.75,0.75) -- (15.55,0.75);
\foreach \x/\l in {10.75/1\,ms, 11.71/10\,ms, 12.67/0.1\,s, 13.63/1\,s, 14.59/10\,s, 15.55/100\,s}
  \node[tick, anchor=north] at (\x,0.75) {\l};
\foreach \y/\l in {1.2/60, 1.95/65, 2.7/70, 3.45/75}
  \node[tick, anchor=east] at (10.75,\y) {\l};
\node[anchor=base, inner sep=0pt, text=fgInk!80] at (13.15,0.12) {time per choice};
\node[rotate=90, anchor=base, inner sep=0pt, text=fgInk!80] at (10.22,2.25) {top-1 (\%)};
\node[anchor=north west, inner sep=1.5pt, fill=fgTeal!9, font=\fontsize{6}{7.2}\selectfont, text=fgTeal] at
  (10.77,3.73) {speed of retrieval};
\foreach \x/\y in {11.463/1.17, 12.318/1.68, 13.411/2.895, 14.712/3.405}
  \filldraw[fill=fgInk!45, draw=white, line width=0.6pt] (\x,\y) circle (2.1pt);
\node[label, text=fgInk!80] at (11.565,1.17) {BM25};
\node[label, text=fgInk!80] at (12.421,1.68) {Hybrid retrieval};
\node[label, text=fgInk!80] at (13.519,2.895) {SkillRouter};
\node[anchor=north, inner sep=2.5pt, text=fgInk!80] at (14.712,3.405) {LLM judge};
\fgStar{13.274}{3.405}{0.15}{fgBlue}
\node[anchor=east, inner sep=0pt, font=\fontsize{7}{8.4}\selectfont\bfseries, text=fgBlue] at (13.076,3.405)
  {\method{}};
\fgChev{13.993}{3.405}{fgBlue}{180}
\node[anchor=south, inner sep=1.5pt, font=\fontsize{7}{8.4}\selectfont\bfseries, text=fgBlue] at (13.993,3.5)
  {31\texttimes};
\end{tikzpicture}%

%% file: sections/related.tex
\section{Related Work}
\label{sec:related}

\paragraph{Agent skills and their libraries.}
An agent skill is a folder of instructions, scripts, and resources that an agent loads on demand, after seeing the
name and description of every installed skill \citep{anthropic2025skills}.
SkillsBench measures how much curated skills help when each task comes with its own \citep{li2026skillsbench}.
Public skills grow fast, from 2,179 to 40,285 on one marketplace in 20 days \citep{ling2026agentskills}, and many are
copies, with two thirds of the analyzed skills in clone pairs \citep{zhu2026latentreuse}.
Showing such a library to the agent is costly, since irrelevant context distracts language models
\citep{shi2023distracted,liu2024lostmiddle}.
\method{} keeps such a library out of the agent's context: a fast System\nobreakdash-I model reads the candidates and
hands the agent only the skills its task needs.

\paragraph{Skill selection.}
By default, the agent chooses its own skills, loading those whose names and descriptions in its catalog match the
task \citep{anthropic2025skills}.
With 1,000 irrelevant skills in the catalog, however, it loads only 27.4\% of the relevant skills, down from 73.6\%
\citep{liu2026lost}.
Retrievers are fast but rank by similarity: SkillRouter trains a full-text retriever and reranker, as hiding skill
bodies costs 37 to 44 points of accuracy \citep{zheng2026skillrouter}, and SkillSeek gives the agent a lookup tool
\citep{yang2026skillseek}.
LLM selectors read the candidates, after retrieval \citep{li2026skillflow} or down a tree of skill categories
\citep{li2026agentskillos}, but take 8 to 41 seconds per choice \citep{liu2026lost}.
\method{} combines the strengths of both: its System\nobreakdash-I model reads the bodies of the candidates, where
look-alikes differ, yet chooses in about 0.4 seconds with Jev, with no model trained for skills.

\paragraph{Fast and slow systems.}
Dual-process theories separate a fast System~I from a slow System~II \citep{kahneman2011thinking,evans2013dual}, and
language-model systems likewise pair a fast model with a slow one \citep{lin2023swiftsage,christakopoulou2024talker}
or route queries between a cheap and a strong model \citep{chen2023frugalgpt,ong2025routellm}.
System\nobreakdash-I models such as Jev answer typed questions with a probability for each option in one forward pass
\citep{typesafe2026jev,onejev,openai2026decisions,chen2026system1arena,lin2026s1arenamm} and already take over
decisions, actions, and evidence search from System~II \citep{barbosa2026pentest,demir2026commit,rahimi2026wireless,
roitman2026guide,huang2026blade,wang2026loopseek}.
\method{} gives them a new role, choosing an agent's skills: since this needs only judgments about the candidates'
text, Jev chooses as accurately as an LLM judge and 31$\times$ faster.

%% file: sections/prelim.tex
\section{Preliminaries}
\label{sec:prelim}

\paragraph{Skills and libraries.}
A skill $s$ is a folder with a file \texttt{SKILL.md}, which gives a name, a short description, and a body of
instructions, and with optional resources such as scripts and templates \citep{anthropic2025skills}.
A library $\mathcal{L}$ collects skills from many sources.
Each task $t$ has its own skills $G_t \subset \mathcal{L}$, those curated for it, and in a noisy library, many other
skills look like them.

\paragraph{Problem setup.}
An agent, which we call System~II, executes a task $t$ over many steps of reasoning and tool use, starting from the
task's instruction and environment.
A selector hands it a set of skills $S_t \subseteq \mathcal{L}$ within a budget $(K,B)$, that is, at most $K$ skills
whose texts total at most $B$ tokens, before the first step and, optionally, during execution.
The agent sees neither the catalog of $\mathcal{L}$ nor a search tool, so it uses only the skills in $S_t$.
A choice is a \emph{hit} if $S_t$ contains a skill of $G_t$, and the execution earns the reward
$R(t, S_t) \in [0, 1]$ that the task's verifier assigns.
With $K = 1$, the selector hands over at most one skill, and with a larger $K$, it also decides how many.

\paragraph{System-I models.}
A System\nobreakdash-I model answers typed questions instead of generating text \citep{typesafe2026jev,onejev}.
Given an input $x$, such as a task and the text of a skill, and a question with a finite set of options, it returns a
probability for each option in one forward pass.
Several questions can share one request, each normalized over its own options.
All our questions are binary, and we write $p(q \mid x)$ for the probability that the answer to question $q$ is yes.
A decision compares this probability with a threshold.

%% file: sections/method.tex
\section{\method{}}
\label{sec:method}

\begin{figure*}[t]
\centering
\input{figures/fig2_method}
\caption{\textbf{\method{} at three times.} System~I profiles each skill at installation and judges its relations
to its neighbors. For a task, it asks four questions about each of the top $N$ retrieved candidates, in parallel
requests, and hands over those that pass in retrieval order (teal), skipping \texttt{xlsx-pro}, a look-alike of the
chosen \texttt{xlsx}. During execution, an event, here a new type of file, makes it ask whether the chosen skills miss
a need, and if so it chooses again. The agent gets only the chosen skills. \textcolor{fgBlue!78}{Bars} are probabilities,
\textcolor{fgAmberD}{amber} where a question fails.}
\label{fig:method}
\end{figure*}
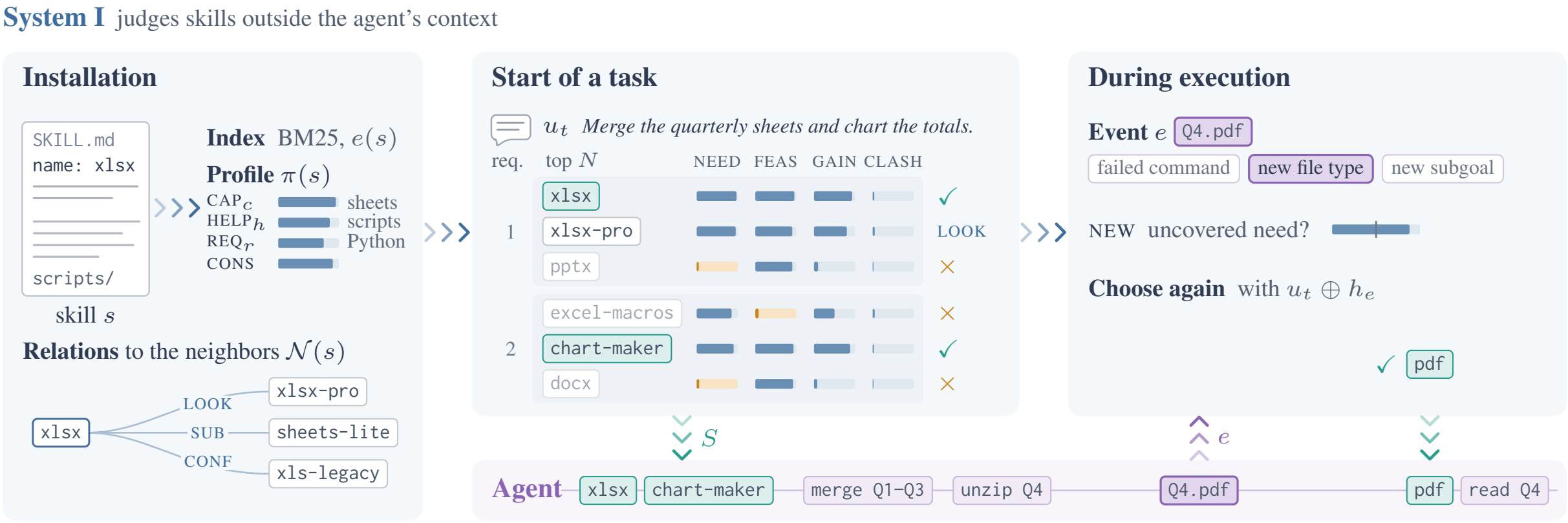

\method{} prepares each skill once, when it is installed, so that a choice during a task only has to read a few
candidates (\cref{fig:method}).
\Cref{sec:install} describes the installation, and \cref{sec:start,sec:during} describe the choices before the
agent's first step and during execution.
Every judgment is a binary question to a System\nobreakdash-I model (\cref{tab:questions}), and the agent receives only
the chosen skills $S_t$, their text in its context and their files in its workspace.

\begin{table}[t]
\centering
\small
\setlength{\tabcolsep}{4pt}
\begin{tabular}{@{}lp{0.74\columnwidth}@{}}
\toprule
Question & Asks \\
\midrule
\multicolumn{2}{@{}l}{\emph{Profile of a skill $s$}} \\
$\textsc{cap}_c$ & Does $s$ deliver capability class $c$? \\
$\textsc{help}_h$ & Does $s$ contain help of kind $h$? \\
$\textsc{req}_r$ & Does using $s$ require $r$? \\
\textsc{cons} & Does the description of $s$ match its body? \\
\midrule
\multicolumn{2}{@{}l}{\emph{Relation of a neighbor $s'$ to $s$}} \\
\textsc{sub} & Can either replace the other? \\
\textsc{look} & Same deliverable but different conditions? \\
\textsc{pre} & Can an output of $s'$ satisfy an input of $s$? \\
\textsc{conf} & Do the two contradict each other? \\
\midrule
\multicolumn{2}{@{}l}{\emph{Choice of a candidate $s$ for a query}} \\
\textsc{need} & Does the task need what $s$ provides? \\
\textsc{feas} & Can $s$ run in the task's environment? \\
\textsc{gain} & Does $s$ add to the task and the chosen skills? \\
\textsc{clash} & Does $s$ contradict the task or a chosen skill? \\
\midrule
\multicolumn{2}{@{}l}{\emph{Event $e$ during execution}} \\
\textsc{new} & Does $e$ raise an uncovered need? \\
\bottomrule
\end{tabular}
\caption{\textbf{Binary questions of System~I}, abridged. Profile questions range over capability classes $c$, kinds
of help $h$, and prerequisites $r$.}
\label{tab:questions}
\end{table}

\subsection{Installing a Skill}
\label{sec:install}
Installation runs once per skill, before any task, and prepares three things that a choice later looks up: an index
for retrieval, a profile of what the skill delivers and requires, and its relations to similar skills.

\paragraph{Indexes.}
Retrieval looks at a skill in two ways, by its words and by its meaning.
Let $\beta(u,s)$ be the BM25 score \citep{robertson2009bm25} of a skill $s$ for a query $u$ over the name, description,
and body of $s$.
The SkillCorpus encoder $e(\cdot)$ \citep{wang2026skillcorpus} embeds queries and an excerpt of each body, and the
hybrid score is
\begin{equation}
  h(u,s)=\lambda\cos(e(u),e(s))+(1-\lambda)\,\hat\beta(u,s),
  \label{eq:hybrid}
\end{equation}
where $\hat\beta$ is BM25 over the embedded excerpt, min--max normalized over the library.

\paragraph{Profile.}
The index tells what a skill is about, and the profile records what it delivers and what it requires.
From an excerpt $x_s$ of the body with stubs of its resources, System~I answers the profile questions
$\mathcal{Q}_\mathrm{prof}$ of \cref{tab:questions}, which give the profile $\pi(s)=\big(p(q\mid
x_s)\big)_{q\in\mathcal{Q}_\mathrm{prof}}$ and the capabilities
\begin{equation}
  C(s)=\big\{c:\ p(\textsc{cap}_c\mid x_s)\ge\tau_c\big\}.
  \label{eq:capabilities}
\end{equation}
The capabilities decide which skills System~I compares next, and the profiles later tell it what the chosen skills
already cover (\cref{sec:during}).

\paragraph{Relations.}
Relations record which skills duplicate or contradict each other, so that the hand-over never gives the agent both.
Since comparing all pairs of skills is too costly, System~I compares each skill $s$ only with its neighbors
$\mathcal{N}(s)$, which the capabilities and the declared inputs and outputs determine.
Let $s'\to s$ mean that $s'$ declares an output that $s$ needs as an input.
Among the skills that share a capability class with $s$ or satisfy $s'\to s$, the neighbors are the $m$ that score
highest in
\begin{equation}
  \cos\big(e(s),e(s')\big)+\eta\,\mathbb{I}[s'\to s].
  \label{eq:neighbors}
\end{equation}
For each neighbor $s'$ and each relation $\rho$ of \cref{tab:questions}, System~I judges the pair from excerpts of
both skills and records $\rho$ if $p(\rho\mid x_{s'},x_s)\ge\tau_\rho$, in either order for the symmetric
\textsc{sub}, \textsc{look}, and \textsc{conf}.
With $[s]$ the group of skills linked to $s$ by \textsc{look}, a skill $s$ is incompatible with a chosen set $S$ if
\begin{equation}
  \begin{aligned}
    \mathrm{inc}(s,S)\iff{}&\exists\,s'\in S:\ s'\in[s]\\
    &\vee\,\textsc{sub}(s,s')\vee\textsc{conf}(s,s').
  \end{aligned}
  \label{eq:incompatible}
\end{equation}

\subsection{Selecting Skills for a Task}
\label{sec:start}
With these records in place, a choice before the agent's first step narrows the library in two stages.
Retrieval keeps a fixed number of candidates, and System~I reads each of them and hands over those that pass, within
the agent's budget.
Formally, a choice takes the query $u$, initially the instruction $u_t$ of task $t$, the environment of $t$, the
skills $S$ chosen so far, and the budget $(K,B)$, and returns the new set $S$ (\cref{alg:choose}).

\paragraph{Candidates.}
The two retrieval scores rank the library for the query $u$, and reciprocal-rank fusion \citep{cormack2009rrf}
merges their top $N$ by rank alone, so that the scores need no calibration and a skill that both rank high comes
first,
\begin{equation}
  r(s)=\sum_{i\in\{\beta,h\}}\frac{\mathbb{I}[\mathrm{rank}_i(s)\le N]}{\kappa+\mathrm{rank}_i(s)}.
  \label{eq:rrf}
\end{equation}
The candidates $\mathcal{K}$ are the $N$ skills with the highest $r(s)$, leaving out the skills already in $S$, those
whose body alone exceeds $B$, and those that declare only operating systems other than the environment's.

\paragraph{Judgments.}
Retrieval only ranks by similarity, so System~I now reads each candidate and judges whether it serves the task.
For each $s\in\mathcal{K}$, it reads $x_{u,s}$, which holds $u$, the environment, $S$, the first $\ell$ tokens of the
body of $s$, its declared dependencies, and stubs of its resources, and answers $p_q(s)=p(q\mid x_{u,s})$ for
$q\in\{\textsc{need},\textsc{feas},\textsc{gain},\textsc{clash}\}$.
Requests hold $b$ candidates each and run in parallel.
A candidate passes if $p_\textsc{need}\ge\tau_\textsc{need}$, $p_\textsc{feas}\ge\tau_\textsc{feas}$,
$p_\textsc{gain}\ge\tau_\textsc{gain}$, and
\begin{equation}
  a(s)=p_\textsc{need}\,p_\textsc{feas}\,p_\textsc{gain}\,(1-\tilde p_\textsc{clash})\ge\tau_a,
  \label{eq:accept}
\end{equation}
where $\tilde p_\textsc{clash}$ is $p_\textsc{clash}$, raised to 1 if $\textsc{conf}(s,s')$ holds for some $s'\in S$.

\paragraph{Hand-over.}
System~I then adds the passing candidates to $S$ in decreasing $r(s)$ until $S$ holds $K$ skills, skipping any $s$
with $\mathrm{inc}(s,S)$ or whose text would exceed $B$ tokens (\cref{alg:choose}).
With $K=1$, it hands over the first candidate that passes, or nothing.
We order by $r(s)$ rather than $a(s)$, since $a(s)$ favors basic or auxiliary skills when several candidates pass
(\cref{app:analysis}).
Apart from retrieval, a choice thus costs $\lceil N/b\rceil$ parallel requests, whatever the size of the library.

\begin{algorithm}[t]
\caption{Choosing skills}
\label{alg:choose}
\begin{algorithmic}[1]
\Require query $u$, environment, chosen skills $S$, budget $(K,B)$
\State $\mathcal{K}\gets$ top-$N$ feasible skills $s\notin S$ by \eqref{eq:rrf}
\State compute $p_q(s)$ for all $s\in\mathcal{K}$ in parallel
\For{$s\in\mathcal{K}$ passing \eqref{eq:accept}, in decreasing $r(s)$}
  \If{$|S|<K$, $\mathrm{tok}(S\cup\{s\})\le B$, and not $\mathrm{inc}(s,S)$}
    \State $S\gets S\cup\{s\}$
  \EndIf
\EndFor
\State \Return $S$
\end{algorithmic}
\end{algorithm}

\subsection{Adding Skills during Execution}
\label{sec:during}
A task's needs can change while the agent works, so System~I may repeat the choice during execution.
An event $e$ occurs when a command fails, a file of a new type appears in the workspace, or the agent switches to
another subgoal in its task list.
Failures in quick succession count as one event.
At each event, System~I judges whether $e$ raises a need that the chosen skills do not cover,
\begin{equation}
  p_\textsc{new}(e)=p\big(\textsc{new}\mid u_t,\,h_e,\,\{\pi(s)\}_{s\in S}\big),
  \label{eq:new}
\end{equation}
where $h_e$ holds the latest steps.
If $p_\textsc{new}(e)\ge\tau_\textsc{new}$ and fewer than $M$ events have triggered a choice, it runs
\cref{alg:choose} with the query $u_t\oplus h_e$ and the remaining budget.
A start budget $K_0<K$ leaves room for such additions.

%% file: figures/fig2_method.tex
\definecolor{fgInk}{HTML}{2F3B52}%
\definecolor{fgMute}{HTML}{767F91}%
\definecolor{fgBlue}{HTML}{3F6E9E}%
\definecolor{fgViolet}{HTML}{8A63B5}%
\definecolor{fgTeal}{HTML}{2A9D8F}%
\definecolor{fgAmber}{HTML}{E9A23B}%
\definecolor{fgAmberD}{HTML}{C98420}%
\newcommand{\fgChev}[4]{%
  \begin{scope}[shift={(#1,#2)}, rotate=#4]%
    \foreach \i/\o in {0/35, 1/65, 2/100}%
      \draw[#3!\o, line width=0.85pt, line cap=round, line join=round]%
        ({-0.22+0.175*\i},0.085) -- ++(0.085,-0.085) -- ++(-0.085,-0.085);%
  \end{scope}}%
\newcommand{\fgBar}[6]{%
  \fill[#6, rounded corners=0.5pt] (#1,{#2-0.05}) rectangle ++(#3,0.1);%
  \fill[#5, rounded corners=0.5pt] (#1,{#2-0.05}) rectangle ++({#3*#4},0.1);}%
\newcommand{\fgRow}[5]{%
  \node[#2, anchor=west] at (5.52,#1) {#3};%
  \foreach \p/\f [count=\q from 0] in {#4} {%
    \ifnum\f=1 \fgBar{7.1+0.6*\q}{#1}{0.42}{\p}{fgAmberD}{fgAmber!30}%
    \else \fgBar{7.1+0.6*\q}{#1}{0.42}{\p}{fgBlue!78}{fgBlue!16}\fi}%
  \node[anchor=west, inner sep=0pt] at (9.55,#1) {#5};}%
\begin{tikzpicture}[x=1cm, y=1cm, font=\fontsize{7}{8.4}\selectfont, text=fgInk, line cap=round,
  head/.style={anchor=base west, inner sep=0pt},
  title/.style={anchor=base west, inner sep=0pt, font=\fontsize{8}{9.6}\selectfont\bfseries},
  label/.style={anchor=west, inner sep=0pt},
  small/.style={font=\fontsize{6}{7.2}\selectfont, inner sep=0pt},
  box/.style={rounded corners=1.3pt, line width=0.4pt, inner xsep=2.2pt, inner ysep=1.1pt, text height=4.5pt,
    text depth=1.4pt},
  chip/.style={box, draw=fgInk!28, fill=white, font=\fontsize{6}{7.2}\selectfont\ttfamily, text=fgInk!90},
  chipT/.style={chip, draw=fgTeal, fill=fgTeal!16},
  chipS/.style={chip, draw=fgBlue, line width=0.55pt},
  chipF/.style={chip, draw=fgInk!16, text=fgInk!45},
  qhead/.style={font=\fontsize{6}{7.2}\selectfont, text=fgInk!80, inner sep=0pt},
  rel/.style={font=\fontsize{6}{7.2}\selectfont, text=fgBlue, fill=fgBlue!5, inner sep=0.8pt},
  act/.style={box, draw=fgViolet!45, fill=fgViolet!13, font=\fontsize{6}{7.2}\selectfont\ttfamily, text=fgInk!85},
  event/.style={act, draw=fgViolet, fill=fgViolet!26, line width=0.6pt},
  tag/.style={box, rounded corners=1.6pt, inner xsep=2.6pt, draw=fgViolet!35, fill=white,
    font=\fontsize{6}{7.2}\selectfont, text=fgInk!70},
  tagOn/.style={tag, draw=fgViolet, fill=fgViolet!26, line width=0.6pt, text=fgInk},
]

\node[head] at (0,5.06) {{\fontsize{8}{9.6}\selectfont\bfseries\color{fgBlue}System~I}\enspace
  {\color{fgInk!82}judges skills outside the agent's context}};
\fill[fgBlue!5, rounded corners=4pt] (0,0) rectangle (4.3,4.8);
\fill[fgBlue!5, rounded corners=4pt] (4.8,1.07) rectangle (10.4,4.8);
\fill[fgBlue!5, rounded corners=4pt] (10.9,1.07) rectangle (16,4.8);
\fill[fgViolet!6, rounded corners=4pt] (4.8,0) rectangle (16,0.62);
\node[title] at (0.2,4.45) {Installation};
\node[title] at (5.0,4.45) {Start of a task};
\node[title] at (11.1,4.45) {During execution};
\fgChev{4.55}{2.95}{fgBlue}{0}
\fgChev{10.65}{2.95}{fgBlue}{0}

\draw[fill=white, draw=fgInk!30, line width=0.45pt, rounded corners=1.5pt] (0.2,2.3) rectangle (1.5,4.08);
\node[label, font=\fontsize{6}{7.2}\selectfont\ttfamily, text=fgMute] at (0.3,3.9) {SKILL.md};
\node[label, font=\fontsize{6}{7.2}\selectfont\ttfamily] at (0.3,3.64) {name: xlsx};
\foreach \y/\b in {3.42/1.38, 3.3/1.12}
  \draw[fgInk!40, line width=0.6pt] (0.32,\y) -- (\b,\y);
\foreach \y/\b in {3.06/1.4, 2.94/1.22, 2.82/1.34, 2.7/0.98}
  \draw[fgMute!55, line width=0.6pt] (0.32,\y) -- (\b,\y);
\node[label, font=\fontsize{6}{7.2}\selectfont\ttfamily, text=fgInk!80] at (0.3,2.47) {scripts/};
\node[anchor=north, inner sep=0pt] at (0.85,2.2) {skill $s$};
\fgChev{1.79}{3.2}{fgBlue}{0}
\node[label] at (2.08,3.9) {\textbf{Index}\enspace{\color{fgInk!82}BM25, $e(s)$}};
\node[label] at (2.08,3.52) {\textbf{Profile} $\pi(s)$};
\foreach \l/\p/\w [count=\k from 0] in {{$\textsc{cap}_c$}/0.95/sheets, {$\textsc{help}_h$}/0.85/scripts,
    {$\textsc{req}_r$}/0.75/Python, {\textsc{cons}}/0.9/{}} {
  \node[label, small] at (2.08,{3.26-0.21*\k}) {\l};
  \fgBar{2.82}{3.26-0.21*\k}{0.62}{\p}{fgBlue!78}{fgBlue!16}
  \node[label, small, text=fgInk!75] at (3.52,{3.26-0.21*\k}) {\w};}
\node[label] at (0.2,1.72) {\textbf{Relations} to the neighbors $\mathcal{N}(s)$};
\foreach \y/\r in {1.32/\textsc{look}, 0.9/\textsc{sub}, 0.48/\textsc{conf}} {
  \draw[fgBlue!45, line width=0.5pt] (0.86,0.9) .. controls (1.5,0.9) and (1.9,\y) .. (2.72,\y);
  \node[rel] at (2.1,{0.9+0.7*(\y-0.9)}) {\r};}
\node[chipS, anchor=west] at (0.3,0.9) {xlsx};
\node[chip, anchor=west] at (2.72,1.32) {xlsx-pro};
\node[chip, anchor=west] at (2.72,0.9) {sheets-lite};
\node[chip, anchor=west] at (2.72,0.48) {xls-legacy};

\draw[fill=white, draw=fgInk!45, line width=0.45pt, rounded corners=1.4pt]
  (5.07,3.9) -- (5.04,3.82) -- (5.16,3.9) -- (5.4,3.9) -- (5.4,4.15) -- (5.0,4.15) -- (5.0,3.9) -- cycle;
\foreach \y/\b in {4.07/5.33, 4.0/5.28}
  \draw[fgMute!80, line width=0.5pt] (5.06,\y) -- (\b,\y);
\node[label] at (5.52,4.02) {$u_t$\enspace{\fontsize{6}{7.2}\selectfont\itshape Merge the quarterly sheets and chart
  the totals.}};
\node[qhead, anchor=base west] at (5.0,3.62) {req.};
\node[qhead, anchor=base west] at (5.55,3.62) {top $N$};
\foreach \q [count=\k from 0] in {\textsc{need}, \textsc{feas}, \textsc{gain}, \textsc{clash}}
  \node[qhead, anchor=base] at ({7.31+0.6*\k},3.62) {\q};
\fill[fgBlue!9, rounded corners=2pt] (5.42,2.4) rectangle (9.42,3.52);
\fill[fgBlue!9, rounded corners=2pt] (5.42,1.2) rectangle (9.42,2.32);
\node[small, text=fgInk!70] at (5.2,2.96) {1};
\node[small, text=fgInk!70] at (5.2,1.76) {2};
\fgRow{3.32}{chipT}{xlsx}{0.97/0, 0.95/0, 0.93/0, 0.04/0}{\color{fgTeal}\checkmark}
\fgRow{2.96}{chip}{xlsx-pro}{0.95/0, 0.9/0, 0.8/0, 0.05/0}{\fontsize{6}{7.2}\selectfont\color{fgBlue}\textsc{look}}
\fgRow{2.6}{chipF}{pptx}{0.05/1, 0.9/0, 0.1/0, 0.02/0}{\color{fgAmberD}$\times$}
\fgRow{2.12}{chipF}{excel-macros}{0.85/0, 0.08/1, 0.5/0, 0.05/0}{\color{fgAmberD}$\times$}
\fgRow{1.76}{chipT}{chart-maker}{0.9/0, 0.93/0, 0.88/0, 0.03/0}{\color{fgTeal}\checkmark}
\fgRow{1.4}{chipF}{docx}{0.06/1, 0.92/0, 0.08/0, 0.02/0}{\color{fgAmberD}$\times$}
\fgChev{6.95}{0.845}{fgTeal}{-90}
\node[label, text=fgTeal] at (7.13,0.845) {$S$};

\node[label] at (11.1,3.98) {\textbf{Event} $e$};
\node[event, anchor=west] at (11.98,3.98) {Q4.pdf};
\node[tag, anchor=west] (t1) at (11.1,3.6) {failed command};
\node[tagOn, anchor=west] (t2) at ([xshift=0.08cm]t1.east) {new file type};
\node[tag, anchor=west] (t3) at ([xshift=0.08cm]t2.east) {new subgoal};
\node[label] at (11.1,2.98) {\textsc{new}\enspace{\color{fgInk!82}uncovered need?}};
\fgBar{13.6}{2.98}{0.9}{0.88}{fgBlue!78}{fgBlue!16}
\draw[fgInk!70, line width=0.5pt] (14.05,2.9) -- (14.05,3.06);
\node[label] at (11.1,2.36) {\textbf{Choose again}\enspace{\color{fgInk!82}with $u_t\oplus h_e$}};
\node[chipT] (p1) at (14.6,1.6) {pdf};
\node[anchor=east, inner sep=0pt, text=fgTeal] at ([xshift=-0.08cm]p1.west) {\checkmark};
\fgChev{12.24}{0.845}{fgViolet}{90}
\node[label, text=fgViolet] at (12.42,0.845) {$e$};
\fgChev{14.6}{0.845}{fgTeal}{-90}

\node[label] at (5.0,0.31) {{\fontsize{8}{9.6}\selectfont\bfseries\color{fgViolet}Agent}};
\draw[fgViolet!40, line width=0.5pt] (5.72,0.31) -- (15.9,0.31);
\node[chipT, anchor=west] (a1) at (5.9,0.31) {xlsx};
\node[chipT, anchor=west] (a2) at ([xshift=0.07cm]a1.east) {chart-maker};
\node[act, anchor=west] (a3) at ([xshift=0.3cm]a2.east) {merge Q1--Q3};
\node[act, anchor=west] (a4) at ([xshift=0.2cm]a3.east) {unzip Q4};
\node[event] at (12.24,0.31) {Q4.pdf};
\node[chipT] (a5) at (14.6,0.31) {pdf};
\node[act, anchor=west] at ([xshift=0.07cm]a5.east) {read Q4};
\end{tikzpicture}%

%% file: sections/experiments.tex
\section{Experiments}
\label{sec:experiments}

We evaluate \method{} in two settings, with one skill per task and with an adaptive number of skills.
\Cref{sec:exp_main} reports how accurately it chooses and how much its choices raise the agent's reward,
\cref{sec:exp_efficiency} what a choice costs and how its accuracy holds up as the library grows,
\cref{sec:exp_analysis} how it copes with constructed look-alikes of the right skills, and
\cref{sec:exp_ablation} which of its parts matter.

\begin{table*}[t]
\centering
\small
\setlength{\tabcolsep}{4.5pt}
\begin{tabular}{@{}lrrrrrrr@{}}
\toprule
\multirow{3}{*}{Method} & \multicolumn{5}{c}{Selection (\%)} & \multicolumn{2}{c}{Reward} \\
\cmidrule(lr){2-6}\cmidrule(l){7-8}
 & One skill & \multicolumn{4}{c}{Adaptive number} & \multirow{2}{*}{One skill} & \multirow{2}{*}{Adaptive} \\
\cmidrule(lr){2-2}\cmidrule(lr){3-6}
 & Top-1 & Hit & Recall & Precision & F1 & & \\
\midrule
\multicolumn{8}{@{}l}{\emph{Agentic search}} \\
System~II Agent Search & 61.8 & 60.6 & 41.7 & 68.7 & 46.4 & 0.232 & 0.268 \\
Skill-Usage, search agent \citep{liu2026skillusage} & 73.6 & 78.2 & 53.5 & 55.7 & 49.1 & 0.270 & 0.271 \\
\midrule
\multicolumn{8}{@{}l}{\emph{Retrieval}} \\
BM25 \citep{robertson2009bm25} & 59.8 & 80.5 & 55.5 & 46.6 & 43.8 & 0.237 & 0.297 \\
LIR, RAG preselection \citep{liu2026lost} & 64.4 & 80.5 & 55.7 & 52.2 & 47.1 & 0.260 & \textbf{0.325} \\
Skill-Usage, semantic search \citep{liu2026skillusage} & 58.6 & 79.3 & 51.8 & 51.9 & 45.8 & 0.249 & 0.277 \\
Hybrid retrieval, \cref{eq:hybrid} & 63.2 & 77.0 & 55.0 & 51.1 & 48.7 & 0.248 & 0.307 \\
SkillSeek \citep{yang2026skillseek} & 50.6 & 63.2 & 36.0 & 36.0 & 32.8 & 0.222 & 0.269 \\
SkillRet \citep{kang2026skillret} & 71.3 & \underline{82.8} & 57.5 & 67.4 & 57.1 & 0.248 & 0.306 \\
SkillRouter \citep{zheng2026skillrouter} & 71.3 & 72.4 & 51.5 & 65.7 & 49.8 & 0.234 & 0.270 \\
\midrule
\multicolumn{8}{@{}l}{\emph{LLM selection}} \\
SR-Agents, LLM reranking \citep{su2026sragents} & 72.4 & \textbf{87.4} & \underline{67.4} & 56.1 & 56.5 & \underline{0.279} & 0.314 \\
SR-Agents, LLM Selection \citep{su2026sragents} & \underline{74.7} & 74.7 & 36.4 & \textbf{74.7} & 45.6 & 0.270 & 0.270 \\
LIR, multi-query RAG + LLM \citep{liu2026lost} & 71.3 & 79.3 & 65.3 & 44.4 & 49.6 & 0.262 & 0.312 \\
AgentSkillOS \citep{li2026agentskillos} & 57.5 & 65.5 & 40.7 & 51.8 & 42.0 & 0.259 & 0.266 \\
LLM judge & \underline{74.7} & 80.5 & 64.6 & 70.4 & 62.5 & 0.277 & 0.298 \\
\midrule
\multicolumn{8}{@{}l}{\emph{Ours}} \\
\method{} - Kev & 73.6 & 80.5 & 65.8 & 68.4 & \underline{62.7} & 0.274 & 0.308 \\
\method{} - d3 & 73.6 & 80.5 & 66.5 & 63.9 & 61.3 & 0.255 & \underline{0.315} \\
\method{} - Jev & \underline{74.7} & 80.5 & 65.2 & \underline{72.9} & 62.1 & 0.275 & 0.303 \\
\quad with additions & \textbf{77.2} & 81.8 & \textbf{67.5} & 69.6 & \textbf{63.3} & \textbf{0.292} & 0.304 \\
\bottomrule
\end{tabular}
\caption{\textbf{Selection accuracy and end-to-end reward of each method.} Selection in \% over the 87 tasks from
10,000 skills: Top-1 and Hit are the shares of tasks that receive one of their own skills, precision counts the tasks
that receive any skill, and System~II Agent Search counts runs. With additions, System~I may hand over more skills
during execution, when a command fails, a new type of file appears, or the agent switches subgoals (\cref{sec:during}),
and its selection counts the skills that each run ends with. Reward: mean of Qwen3.6-35B-A3B over eight runs
per task. \Cref{app:published}
lists more variants of the methods from other papers. Best in \textbf{bold}, second best \underline{underlined}.}
\label{tab:main}
\end{table*}

\subsection{Setup}
\label{sec:exp_setup}

\paragraph{Tasks and library.}
We use the 87 tasks of SkillsBench \citep{li2026skillsbench}.
Our library of 10,000 skills combines the 209 skills of SkillsBench with 9,791 public skills from the skill pool of SkillRouter
\citep{zheng2026skillrouter}.
Only a task's own skills count as correct, since they were curated for it.
A public skill counts as a miss even if it shares a name with one of them, because it may differ in what the task
needs.
Some of these same-name skills, for example, are less informative than the task's own or lack its files.

\paragraph{Settings.}
With one skill per task ($K=1$), every method hands over at most one skill before the agent's first step.
With an adaptive number ($K=8$), every method decides how many skills to hand over.
Both settings allow $B=16{,}384$ tokens of skill text.
Additions during execution (\cref{sec:during}) extend either setting, with $K_0=1$, $K=2$, and $M=8$ for one skill
and with $K_0=K=8$ and $M=16$ for the adaptive number.

\paragraph{Baselines.}
We group the baselines by how they choose.
\begin{itemize}[leftmargin=*,itemsep=1pt,topsep=2pt]
  \item \textbf{Agentic search.} An agent searches the library itself. In System~II Agent Search, the agent that
  executes the task, System~II, does so, as agents do today: since the catalog does not fit in its context, it queries
  a BM25 search tool that returns five skills at a time, starting at its first step, and loads at most $K$ skills
  within the same budget. In the search agent of Skill-Usage \citep{liu2026skillusage}, a separate agent queries the
  library repeatedly and picks the skills.
  \item \textbf{Retrieval.} BM25 \citep{robertson2009bm25} ranks skills by their full text, while the RAG preselection
  of Lost in Implicit Routing \citep[LIR;][]{liu2026lost} and the semantic search of Skill-Usage rank them by the
  similarity of their embeddings to the task. SkillSeek \citep{yang2026skillseek}, SkillRet \citep{kang2026skillret},
  and SkillRouter \citep{zheng2026skillrouter} also rerank the top candidates of a dense retriever, SkillSeek with
  general-purpose models and the other two with models trained for skills. As a reference, we also report hybrid
  retrieval by \cref{eq:hybrid}.
  \item \textbf{LLM selection.} An LLM reads candidates and chooses. SR-Agents \citep{su2026sragents} lets it rerank
  the top 50 of BM25 (LLM reranking) or pick one of them (LLM Selection), LIR lets it pick among the results of several queries that it writes
  (multi-query RAG + LLM), and AgentSkillOS \citep{li2026agentskillos} lets it descend a capability tree that it
  builds over the library. Our LLM judge, Qwen3.8-27B \citep{qwen2026qwen38} without reasoning, answers the same
  questions about the same candidates as \method{}, but generates its answers as text, whereas System~I returns the
  probability of each answer in one forward pass.
\end{itemize}
We run the methods of other papers from their official code, and SkillSeek from its paper, with every LLM step on a
local Qwen3.8-27B (\cref{app:published}).
With an adaptive number, the baselines' cutoffs are tuned on these tasks by five-fold cross-validation, whereas
\method{} keeps its fixed thresholds.
These thresholds were chosen on 26 of the 87 tasks.
On the other 61, the selection results hold, and every \method{} row still earns more than System~II Agent Search
(\cref{app:thresholds}).
We run \method{} with Jev \citep{typesafe2026jev} and the open-weight Kev-27B \citep{palmer2026kev27b}, trained further from Qwen3.8-27B, and d3
\citep{vllmsr2026d3} as System~I, with the hyperparameters of \cref{tab:hyper} in the appendix.

\paragraph{Agent and protocol.}
End to end, an OpenHands agent \citep{wang2025openhands} runs each task for at most 60 steps with Qwen3.6-35B-A3B
\citep{qwen2026qwen36} in FP8 and reasoning turned off, since an agent that reasons less relies more on its skills.
We repeat the comparison with System~II Agent Search on Qwen3.5-9B \citep{qwen2026qwen35}.
Handed-over skills enter the agent's context, and their files its workspace.
Choices made before execution are usually replayed in all eight runs of a task, so runs differ only in execution.
The reward is the task verifier's score in $[0,1]$, averaged over runs and tasks.

\subsection{Main Results}
\label{sec:exp_main}

\paragraph{Selection.}
Judging the candidates lets \method{} choose as accurately as an LLM judge and more accurately than retrieval or the
agent's own search (\cref{tab:main}).
With one skill per task, \method{} with Jev picks one of a task's own skills first for 74.7\% of the tasks, as often
as the LLM judge, which reads the same candidates.
The best retrieval, which reranks with models trained for skills, reaches 71.3\%, and System~II Agent Search only
61.8\%.
Skill-Usage's search agent comes close, at 73.6\%, but takes 271 seconds per task (\cref{tab:efficiency}).
When each method decides how many skills to hand over, \method{} reaches an F1 of 62.1, close to the LLM judge's 62.5
and above the best retrieval's 57.1.
Its additions during execution raise both, to 77.2\% and an F1 of 63.3, the most of all methods.
The hit rate favors methods that hand over a few skills on every task, such as the LLM reranking of SR-Agents and
SkillRet, since it ignores wrong skills, while \method{} hands over none when no candidate passes.
Given as many skills per task as \method{}, both reach 77.0\% of the tasks, against its 80.5\%.
The LLM reranking also pays in unrelated skills, handing over three times as much unrelated skill text as \method{}
(\cref{tab:efficiency}), which the agent rereads at every step.

\paragraph{Reward.}
With \method{}, the agent earns more reward than with its own search, in both settings.
With one skill per task, \method{} with Jev raises the mean reward over System~II Agent Search by 18\%, from 0.232 to
0.275 (\cref{tab:main}), and by 23\% with the smaller Qwen3.5-9B as the agent.
With its additions during execution, it earns even more, 0.292, the most of all methods.
With an adaptive number, it earns 13\% more than System~II Agent Search, but some baselines earn more, up to 0.325
for LIR's RAG preselection, which hands over twice as much skill text as \method{}, three quarters of it unrelated
(\cref{tab:efficiency}).
The LLM judge, which reads the same candidates, earns about as much as \method{} with Jev in both settings, but takes
31 times as long per choice (\cref{sec:exp_efficiency}).

\paragraph{Open-weight System~I.}
\method{} does not depend on Jev.
With the open-weight Kev-27B or d3 as System~I, it picks a task's own skill first for 73.6\% of the tasks, against
74.7\% with Jev.
With one skill per task, it still raises the reward over System~II Agent Search, to 0.274 and 0.255, and with d3 it
earns 0.016 and 0.034 more than the first choices of SkillRouter and BM25 in paired comparisons (\cref{app:e2e}).
With an adaptive number, it earns 0.308 and 0.315, slightly more than with Jev.

\begin{table}[t]
\centering
\small
\setlength{\tabcolsep}{3pt}
\definecolor{unrelRed}{HTML}{E57373}%
\newcommand{\rd}[1]{\textcolor{unrelRed}{#1}}%
\newcommand{\gr}[1]{\textcolor{black!42}{#1}}%
\resizebox{\columnwidth}{!}{%
\begin{tabular}{@{}lrrrrrr@{}}
\toprule
\multirow{2}{*}{Method} & \multirow{2}{*}{Time} & \multirow{2}{*}{GPUs} & \multicolumn{2}{c}{One skill} &
  \multicolumn{2}{c}{Adaptive} \\
\cmidrule(lr){4-5}\cmidrule(l){6-7}
 & & & Tokens & Unrel. & Tokens & Unrel. \\
\midrule
System~II Agent Search & 2.6\,s & 1 & 1,331 & 429 (32\%) & 2,111 & 714 (34\%) \\
\gr{Skill-Usage, search agent} & \rd{271\,s} & \gr{2} & \gr{1,586} & \gr{479 (30\%)} & \gr{4,057} & \rd{2,217 (55\%)} \\
\gr{BM25} & \gr{6\,ms} & \gr{0} & \gr{2,478} & \rd{1,421 (57\%)} & \gr{10,619} & \rd{8,687 (82\%)} \\
\gr{LIR, RAG preselection} & \gr{0.11\,s} & \gr{1} & \gr{1,476} & \gr{502 (34\%)} & \gr{7,585} & \rd{5,681 (75\%)} \\
SkillRet & 2.9\,s & 1 & 1,291 & 285 (22\%) & 3,266 & 1,353 (41\%) \\
\gr{SkillRouter} & \gr{0.59\,s} & \gr{1} & \gr{1,392} & \gr{399 (29\%)} & \gr{3,612} & \rd{2,005 (56\%)} \\
\gr{SR-Agents, LLM reranking} & \gr{2.7\,s} & \gr{1} & \gr{2,093} & \gr{861 (41\%)} & \gr{6,770} & \rd{4,572 (68\%)} \\
\gr{LIR, multi-query} & \gr{5.4\,s} & \gr{1} & \gr{1,417} & \gr{399 (28\%)} & \gr{5,791} & \rd{3,544 (61\%)} \\
\gr{AgentSkillOS} & \rd{122\,s} & \gr{1} & \gr{1,557} & \gr{708 (45\%)} & \gr{3,243} & \rd{1,856 (57\%)} \\
\gr{LLM judge} & \rd{13.4\,s} & \gr{1} & \gr{1,718} & \gr{594 (35\%)} & \gr{3,651} & \gr{1,501 (41\%)} \\
\midrule
\method{} - Kev & 1.9\,s\rlap{$^\dagger$} & 1 & 1,711 & 542 (32\%) & 4,044 & 1,754 (43\%) \\
\method{} - Jev & \textbf{0.43\,s} & 1 & 1,495 & 360 (24\%) & 3,729 & 1,541 (41\%) \\
\quad with additions & 0.62\,s & 1 & 2,140 & 710 (33\%) & 4,104 & 1,795 (44\%) \\
\bottomrule
\end{tabular}}
\caption{\textbf{Time and context efficiency.} Median time per choice with one skill per task on NVIDIA A100 GPUs,
including encoding the query, and tokens of skill text per task, in all and from skills that are not the task's own (Unrel., with their share
in parentheses). For System~II Agent Search, Time runs from the start of a run to its first loaded skill, and tokens
are per run. \rd{Red}: a choice takes more than 10\,s, or more than half of the tokens are unrelated; methods with such
a number are in \gr{gray}. \textbf{Bold}: the fastest method not in gray. $^\dagger$Can be made faster with hardware
and infrastructure support
(\cref{app:open_speed}).}
\label{tab:efficiency}
\end{table}

\subsection{Efficiency and Scalability}
\label{sec:exp_efficiency}

\paragraph{Time.}
\method{} reads the candidates like an LLM judge but chooses at the speed of retrieval (\cref{tab:efficiency}).
A choice with Jev takes 0.43 seconds, 31$\times$ faster than the LLM judge and 1.4$\times$ faster than SkillRouter,
and it stays this fast as the library grows, since System~I always reads the same number of candidates in parallel.
It costs about \$0.002, and installing the 10,000 skills costs about \$11 (\cref{app:implementation}).
With Kev-27B, a choice takes 1.9 seconds on one A100, 7$\times$ faster than the LLM judge, and it can be made faster
with hardware and infrastructure support (\cref{app:open_speed}).

\paragraph{Context.}
\method{} also hands the agent less unrelated text than most methods (\cref{tab:efficiency}).
With one skill per task, 24\% of the skill text that it hands over with Jev comes from skills that are not the task's
own, less than for any other method but SkillRet.
With an adaptive number, this share stays below half, at 41\%, while more than half is unrelated for seven of the ten
baselines.
BM25 reaches the same hit rate as \method{}, 80.5\%, only by handing over nearly three times as much skill text, and
most of its text is unrelated: 57\% with one skill and 82\% with an adaptive number.

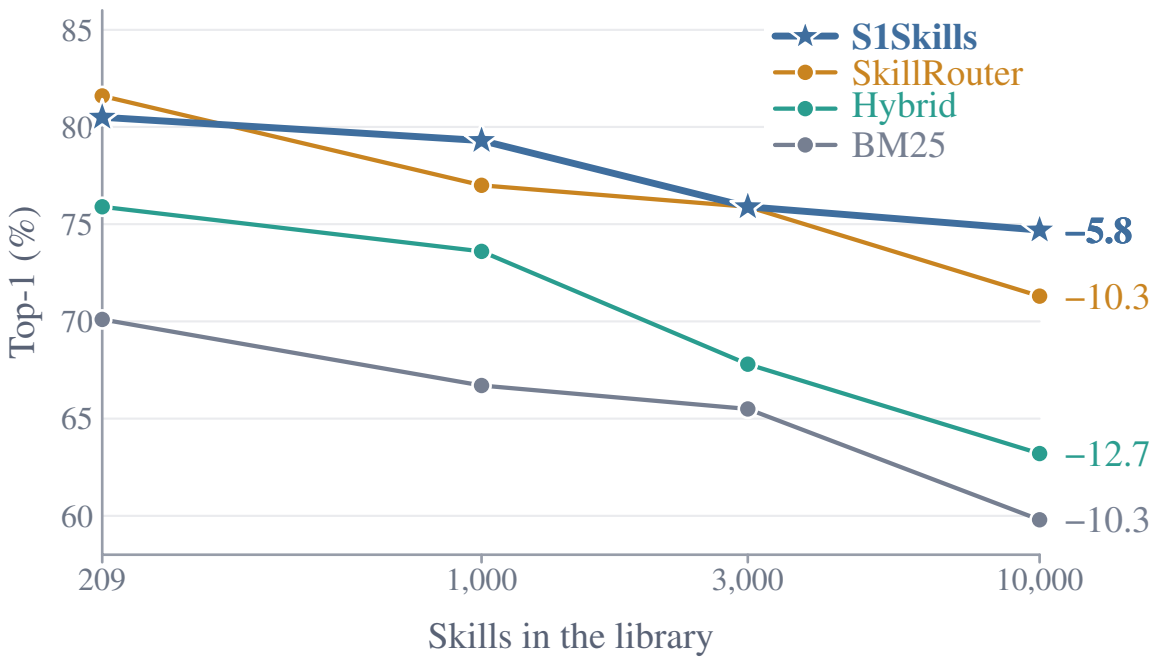
\begin{figure}[t]
\centering
\input{figures/fig_growth}
\caption{\textbf{Scalability with library size.} Top-1 accuracy with one skill per task as the library grows, on a log
scale. The number at the end of each line is its drop from 209 to 10,000 skills. Each library keeps the 209 skills of
SkillsBench, adds public skills drawn at random, and contains the smaller ones.}
\label{fig:growth}
\end{figure}

\paragraph{Library size.}
\method{} loses the least accuracy as the library grows (\cref{fig:growth}).
We shrink the library by keeping the 209 skills of SkillsBench and fewer public skills, drawn at random.
From 209 to 10,000 skills, the top-1 accuracy of \method{} falls by 5.8 points, against 10.3 for BM25 and SkillRouter
and 12.7 for hybrid retrieval.
SkillRouter, whose reranker is trained for skills, is slightly ahead with the 209 SkillsBench skills alone, while
\method{} matches or passes it from 1,000 skills on.

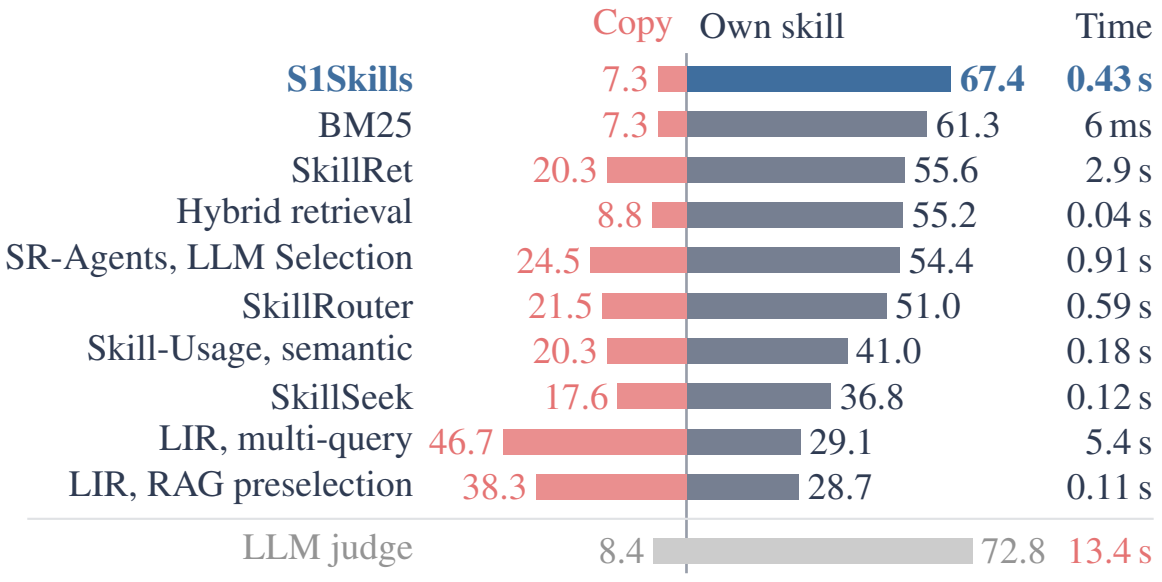
\begin{figure}[t]
\centering
\input{figures/fig_copies}
\caption{\textbf{First choices among constructed look-alikes.} Share of the 87 tasks, in \%, whose first choice with
one skill per task is the task's own skill (Own skill) or its copy (Copy), over the three libraries with copies
together (\cref{app:copies}), and the median time per choice, measured as in \cref{tab:efficiency}. Methods under
10\,s per choice are sorted by Own skill, and the LLM judge, which takes longer, is in \textcolor{black!42}{gray}.
Methods as in \cref{tab:main}, which has their accuracy without copies, and \cref{tab:copies} gives each library.}
\label{fig:copies}
\end{figure}

\subsection{Analysis of Look-Alikes}
\label{sec:exp_analysis}

\method{} tells a task's skill from constructed look-alikes nearly as well as an LLM judge, and better than every
method at the speed of retrieval (\cref{fig:copies}).
As look-alikes, we build three libraries that each add to our 10,000 skills one copy of each of the 209 SkillsBench
skills of our tasks, with the same name and an identifier that does not reveal it: copies with a \emph{wrong body}, carrying another skill's body; \emph{exaggerated}
copies, whose description promises more than their shortened body; and \emph{truncated} copies, which keep only the
start of the body (\cref{app:copies}).
Over the three libraries, \method{} picks the task's own skill first for 67.4\% of the tasks, more often than any
other method under 10 seconds per choice, and its copy for 7.3\%, as rarely as BM25, while most of these methods pick
the copy for a fifth of the tasks or more.
Only the LLM judge picks the task's own skill more often, for 72.8\%, but it takes 31 times as long per choice.
\method{} is also the only method that never picks a copy with a wrong body, which BM25 picks for 19.5\% of the tasks
(\cref{tab:copies}).

\begin{table}[t]
\centering
\small
\setlength{\tabcolsep}{3.2pt}
\begin{tabular}{@{}lrrrr@{}}
\toprule
\multirow{2}{*}{Variant} & One & \multicolumn{2}{c}{Adapt.} & \multirow{2}{*}{Time} \\
\cmidrule(lr){2-2}\cmidrule(lr){3-4}
 & Top-1 & F1 & Tokens & \\
\midrule
\method{} (ours) & 74.7 & 62.1 & 3,729 & 0.43\,s \\
\quad without judgments & 60.9 & -- & -- & -- \\
\quad SkillRouter reranker (0.6B) & 73.6 & 53.6 & 5,347 & 0.62\,s \\
\quad Qwen3 reranker (0.6B) & 71.3 & 56.1 & 5,660 & 0.62\,s \\
\quad Qwen3 reranker (8B) & 71.3 & 56.5 & 6,683 & 2.8\,s \\
\quad without relations & 74.7 & 62.1 & 4,394 & -- \\
\quad identifiers hidden & 73.6 & 60.0 & 3,934 & -- \\
\bottomrule
\end{tabular}
\caption{\textbf{Ablation on the components of \method{}.} \method{} with Jev, with one skill per task (One) or an
adaptive number (Adapt.). Without judgments, \method{} hands over its first candidate by $r(s)$ and has no rule for
how many, and relations change no choice of one skill.
A reranker, that of SkillRouter \citep{zheng2026skillrouter} or of Qwen3 \citep{zhang2025qwen3embedding}, replaces the
judgments with its score of each candidate and hands over the top candidate or, with an adaptive number, those above a score cutoff chosen on the 26 tasks
that set the thresholds of \method{} (\cref{app:thresholds}). Time: median per choice with one skill per task on NVIDIA A100 GPUs, as in \cref{tab:efficiency}.
--: not applicable or not measured separately.}
\label{tab:ablation}
\end{table}

\subsection{Ablations}
\label{sec:exp_ablation}

\paragraph{Judgments.}
The judgments of System~I (\cref{sec:start}) make the choice accurate.
Without them, the top-1 accuracy falls from 74.7\% to 60.9\%, about the level of BM25 (\cref{tab:ablation}).
Above all, they tell how many skills to hand over, which a reranker on the same candidates cannot.
With an adaptive number, \method{} reaches an F1 of 62.1, while the rerankers, with cutoffs chosen on the same 26
tasks as its thresholds, reach only 53.6 to 56.5.
They also hand over 43\% to 79\% more skill text, of which 60\% to 64\% is unrelated, against 41\%, and take 0.62
seconds per choice with 0.6B parameters and 2.8 seconds with 8B, against 0.43.
With one question instead of four, Jev chooses about as well on our library but lets through more misleading
copies, 52\% against 44\%, and twice as many with a wrong body (\cref{app:analysis}).
The four questions take only 9\% longer, since a System\nobreakdash-I model answers them all from one reading.
Since nothing is trained, the judgments do not rely on the identifiers of SkillsBench skills, which contain the names
of their tasks: hiding them lowers the accuracy only to 73.6\%.

\paragraph{Relations.}
The relations recorded at installation (\cref{sec:install}) save tokens.
With an adaptive number, they cut the tokens per task by 15\% at the same F1, since they skip substitutes and
look-alikes of the skills already chosen.

\paragraph{Additions during execution.}
Without the additions during execution (\cref{sec:during}), fewer runs end with one of the task's own skills, 74.7\%
against 77.2\%, and the reward with one skill per task falls from 0.292 to 0.275 (\cref{tab:main}).
With them, a skill is added in 42\% of the runs, and the runs take only 4\% longer, although the agent waits for
every choice, which is where the speed of System~I matters most.
With an adaptive number they matter less: a skill is added in only 11\% of the runs, and the reward barely moves,
from 0.303 to 0.304.

%% file: figures/fig_growth.tex
\definecolor{fgInk}{HTML}{2F3B52}%
\definecolor{fgBlue}{HTML}{3F6E9E}%
\definecolor{fgTeal}{HTML}{2A9D8F}%
\definecolor{fgAmberD}{HTML}{C98420}%
\definecolor{fgMute}{HTML}{767F91}%
\newcommand{\fgStar}[4]{%
  \filldraw[fill=#4, draw=white, line width=0.5pt, line join=round] (#1,#2) +(90:#3) -- +(126:0.4*#3)%
    -- +(162:#3) -- +(198:0.4*#3) -- +(234:#3) -- +(270:0.4*#3) -- +(306:#3) -- +(342:0.4*#3) -- +(18:#3)%
    -- +(54:0.4*#3) -- cycle;}%
\newcommand{\fgLine}[3]{%
  \foreach \x/\y [count=\k] in {#2} {\ifnum\k>1 \draw[#1, line width=#3] (\px,\py) -- (\x,\y);\fi
    \xdef\px{\x}\xdef\py{\y}}%
  \foreach \x/\y in {#2} \filldraw[fill=#1, draw=white, line width=0.5pt] (\x,\y) circle (1.7pt);}%
\begin{tikzpicture}[x=1cm, y=1cm, font=\fontsize{7}{8.4}\selectfont, text=fgInk, line cap=round, line join=round,
  tick/.style={font=\fontsize{6}{7.2}\selectfont, text=fgInk!70, inner sep=1.5pt},
  drop/.style={anchor=west, inner sep=0pt, font=\fontsize{7}{8.4}\selectfont},
  key/.style={anchor=west, inner sep=0pt, font=\fontsize{7}{8.4}\selectfont},
]
\foreach \y/\l in {0.257/60, 0.9/65, 1.543/70, 2.186/75, 2.829/80, 3.471/85} {
  \draw[fgInk!10, line width=0.4pt] (0,\y) -- (6.2,\y);
  \node[tick, anchor=east] at (0,\y) {\l};}
\draw[fgInk!50, line width=0.5pt] (0,3.6) -- (0,0) -- (6.2,0);
\foreach \x/\l in {0/209, 2.509/{1,000}, 4.27/{3,000}, 6.2/{10,000}} {
  \draw[fgInk!50, line width=0.5pt] (\x,0) -- (\x,-0.05);
  \node[tick, anchor=north] at (\x,-0.03) {\l};}
\node[anchor=base, inner sep=0pt, text=fgInk!80] at (3.1,-0.62) {Skills in the library};
\node[rotate=90, anchor=base, inner sep=0pt, text=fgInk!80] at (-0.45,1.8) {Top-1 (\%)};
\fgLine{fgMute}{0/1.556, 2.509/1.119, 4.27/0.964, 6.2/0.231}{0.8pt}
\fgLine{fgTeal}{0/2.301, 2.509/2.006, 4.27/1.26, 6.2/0.669}{0.8pt}
\fgLine{fgAmberD}{0/3.034, 2.509/2.443, 4.27/2.301, 6.2/1.71}{0.8pt}
\draw[fgBlue, line width=1.3pt] plot coordinates {(0,2.893) (2.509,2.739) (4.27,2.301) (6.2,2.147)};
\foreach \x/\y in {0/2.893, 2.509/2.739, 4.27/2.301, 6.2/2.147} \fgStar{\x}{\y}{0.12}{fgBlue}
\node[drop, text=fgBlue, font=\fontsize{7}{8.4}\selectfont\bfseries] at (6.36,2.147) {\textminus5.8};
\node[drop, text=fgAmberD] at (6.36,1.71) {\textminus10.3};
\node[drop, text=fgTeal] at (6.36,0.669) {\textminus12.7};
\node[drop, text=fgMute] at (6.36,0.231) {\textminus10.3};
\fill[white] (4.38,2.58) rectangle (6.22,3.56);
\draw[fgBlue, line width=1.3pt] (4.45,3.43) -- (4.85,3.43);
\fgStar{4.65}{3.43}{0.11}{fgBlue}
\node[key, text=fgBlue, font=\fontsize{7}{8.4}\selectfont\bfseries] at (4.95,3.43) {\method{}};
\foreach \y/\c/\n in {3.19/fgAmberD/SkillRouter, 2.95/fgTeal/Hybrid, 2.71/fgMute/BM25} {
  \draw[\c, line width=0.8pt] (4.45,\y) -- (4.85,\y);
  \filldraw[fill=\c, draw=white, line width=0.5pt] (4.65,\y) circle (1.7pt);
  \node[key, text=\c] at (4.95,\y) {\n};}
\end{tikzpicture}%

%% file: figures/fig_copies.tex
\definecolor{fgInk}{HTML}{2F3B52}%
\definecolor{fgBlue}{HTML}{3F6E9E}%
\definecolor{fgMute}{HTML}{767F91}%
\definecolor{fgRed}{HTML}{E57373}%
\def\sc{0.026}\def\xn{2.56}\def\xz{4.36}\def\xt{7.45}%
\newcommand{\fgRow}[5]{%
  \node[lab, anchor=east] at (\xn,#1) {#2};
  \fill[fgMute] (\xz,#1-0.085) rectangle ({\xz+#3*\sc},#1+0.085);
  \fill[fgRed!80] ({\xz-#4*\sc},#1-0.085) rectangle (\xz,#1+0.085);
  \node[lab, anchor=west] at ({\xz+#3*\sc+0.05},#1) {#3};
  \node[lab, anchor=east, text=fgRed] at ({\xz-#4*\sc-0.05},#1) {#4};
  \node[lab, anchor=east] at (\xt,#1) {#5};}%
\begin{tikzpicture}[x=1cm, y=1cm, font=\fontsize{7}{8.4}\selectfont, text=fgInk,
  lab/.style={inner sep=0pt, font=\fontsize{7}{8.4}\selectfont},
]
\node[lab, anchor=east, text=fgRed] at (\xz-0.08,3.65) {Copy};
\node[lab, anchor=west] at (\xz+0.08,3.65) {Own skill};
\node[lab, anchor=east] at (\xt,3.65) {Time};
\draw[fgInk!50, line width=0.5pt] (\xz,3.47) -- (\xz,0.03);
\node[lab, anchor=east, text=fgBlue, font=\fontsize{7}{8.4}\selectfont\bfseries] at (\xn,3.3) {\method{}};
\fill[fgBlue] (\xz,3.3-0.085) rectangle ({\xz+67.4*\sc},3.3+0.085);
\fill[fgRed!80] ({\xz-7.3*\sc},3.3-0.085) rectangle (\xz,3.3+0.085);
\node[lab, anchor=west, text=fgBlue, font=\fontsize{7}{8.4}\selectfont\bfseries] at ({\xz+67.4*\sc+0.05},3.3) {67.4};
\node[lab, anchor=east, text=fgRed] at ({\xz-7.3*\sc-0.05},3.3) {7.3};
\node[lab, anchor=east, text=fgBlue, font=\fontsize{7}{8.4}\selectfont\bfseries] at (\xt,3.3) {0.43\,s};
\fgRow{3.0}{BM25}{61.3}{7.3}{6\,ms}
\fgRow{2.7}{SkillRet}{55.6}{20.3}{2.9\,s}
\fgRow{2.4}{Hybrid retrieval}{55.2}{8.8}{0.04\,s}
\fgRow{2.1}{SR-Agents, LLM Selection}{54.4}{24.5}{0.91\,s}
\fgRow{1.8}{SkillRouter}{51.0}{21.5}{0.59\,s}
\fgRow{1.5}{Skill-Usage, semantic}{41.0}{20.3}{0.18\,s}
\fgRow{1.2}{SkillSeek}{36.8}{17.6}{0.12\,s}
\fgRow{0.9}{LIR, multi-query}{29.1}{46.7}{5.4\,s}
\fgRow{0.6}{LIR, RAG preselection}{28.7}{38.3}{0.11\,s}
\draw[fgInk!15, line width=0.4pt] (0,0.39) -- (\xt,0.39);
\node[lab, anchor=east, text=black!42] at (\xn,0.18) {LLM judge};
\fill[black!20] (\xz,0.18-0.085) rectangle ({\xz+72.8*\sc},0.18+0.085);
\fill[black!20] ({\xz-8.4*\sc},0.18-0.085) rectangle (\xz,0.18+0.085);
\node[lab, anchor=west, text=black!42] at ({\xz+72.8*\sc+0.05},0.18) {72.8};
\node[lab, anchor=east, text=black!42] at ({\xz-8.4*\sc-0.05},0.18) {8.4};
\node[lab, anchor=east, text=fgRed] at (\xt,0.18) {13.4\,s};
\end{tikzpicture}%

%% file: sections/conclusion.tex
\section{Conclusion}
\label{sec:conclusion}

We presented \method{}, which moves the choice of skills out of the agent: a System\nobreakdash-I model judges
candidates from the library outside the agent's context and hands over the skills a task needs, before and during
execution, while the agent, as System~II, only executes.
On SkillsBench with a noisy library of 10,000 skills, \method{} chooses as accurately as an LLM judge at the speed of
retrieval.
Its choices raise the agent's reward over the agent's own search, and open-weight System\nobreakdash-I models choose
nearly as well as Jev.
These results suggest that an agent need not choose its own skills: fast judgments outside its context choose better
than its own search, in a fraction of the time.
Future work can let System~I choose other parts of the agent's context in the same way, such as its tools and
memories.

%% file: sections/statements.tex
\section*{Limitations}
We count only a task's own skills as correct, since they were curated for the task.
A public skill that would serve the task as well counts as a miss, so the accuracy of every method is a lower bound.
The thresholds of \method{} were chosen on 26 of the 87 tasks and kept fixed for every library and System-I model,
and its selection results hold on the other 61 (\cref{app:thresholds}).
The reward also depends on how the agent uses the chosen skills.
We do not study which System~II models make better use of them.
How much and how consistently the skills help different System~II models, which \cref{tab:agents} begins to examine,
also deserves further study.
Finally, open-weight System-I models nearly match the accuracy of Jev but choose more slowly on current inference
engines, and we do not explore how to design engines that let them choose faster.

%% file: sections/appendix.tex
\section{Implementation Details}
\label{app:implementation}

\cref{tab:hyper} lists the values of the hyperparameters in \cref{sec:method}.
The profile asks about 16 capability classes (development, frontend and UI, DevOps and infrastructure, data, AI and
ML, testing, security, authentication, document processing, writing, multimedia, communication, workflow,
productivity, meta, other), five kinds of help (executable code, specifications, procedures, constraints, generic
advice), and ten prerequisites (network, credentials, GPU, code repository, local runtime, operating system, input
artifact, structured input, external service, human interaction), together with the consistency of the description,
32 questions in two requests.

\paragraph{Installation cost.}
For our 10,000-skill library, profiling the 9,791 public skills took 19,582 requests to Jev (about 48 minutes,
\$2.85), and relating all 10,000 skills took 9,417 requests with 376,680 judgments over 94,170 ordered pairs (about
42 minutes, \$7.98), about 1.5 hours and \$11 in all.
Installation is faster than the one-time setup of AgentSkillOS, which also runs a model over every skill before any
task: building its capability tree of the same library took 2.3 hours with Qwen3.8-27B on four A6000 GPUs.
The relations hold 2,284 substitute, 288 look-alike, 6,164 prerequisite, and 1,738 conflict edges.

\paragraph{Query encoding.}
Encoding a new query takes 0.03~seconds on one NVIDIA A100 GPU in bfloat16 and about 2.3~seconds on eight CPU
threads.
The selection times that we report are measured on NVIDIA A100 GPUs with 80\,GB, place the encoder on a GPU, and
include the encoding.
Jev is a hosted service, so its time adds its response time to the encoding.

\paragraph{Faster open-weight System~I.}
\label{app:open_speed}
Open-weight System-I models can choose much faster with hardware and infrastructure support.
We first timed Kev-27B on the NVIDIA RTX A6000 GPUs with 48\,GB of our other experiments, where a choice took
131~seconds.
As Kev does not natively support multi-GPU deployment and Kev-27B does not fit in the memory of a single A6000, it ran
split over two A6000 GPUs, three tasks at a time, without the fused kernels and CUDA graphs of its official serving,
so its linear-attention layers fell back to a slow reference implementation.
We therefore measure all times on NVIDIA A100 GPUs with 80\,GB, on which Kev-27B fits on one GPU and runs with its
official kernels; we also optimized what it reads, 100 tokens of each candidate instead of 1,000, and the remaining
batches of candidates only when none in the first batch passes, to make a choice take 1.9~seconds
(\cref{tab:efficiency}).
Inference engines such as vLLM \citep{kwon2023vllm} and SGLang \citep{zheng2024sglang} could split Kev over several
GPUs, but they cannot serve it yet, since its decision head needs its own server.
Its server could also reuse more of its computation: it reuses the reading of a request only when its task and
candidates both repeat, although all requests of a choice read the same task.
Either would make a choice faster.

\paragraph{Thresholds.}
\label{app:thresholds}
The thresholds of \cref{eq:accept} were chosen by F1 on 26 calibration tasks of SkillsBench in a preliminary study
and have not changed since.
Since these tasks are among the 87 of \cref{tab:main}, \cref{tab:holdout} repeats \cref{tab:main} on the other
61 tasks, with the same choices and runs.
The selection results hold on them.
\method{} with additions still ranks first in top-1 and F1, and the three System-I models and the LLM judge still
choose with a higher F1 than every method from other papers.
The calibration tasks are easier for nearly every method, not only for \method{}: the other methods pick a correct
skill first for a median of 13 points more of the calibration tasks than of the held-out tasks, and \method{} with
Jev for 8.6 points more.
End to end, every \method{} row still earns more than System~II Agent Search on the held-out tasks.

\begin{table*}[t]
\centering
\small
\setlength{\tabcolsep}{4.5pt}
\begin{tabular}{@{}lrrrrrrr@{}}
\toprule
\multirow{3}{*}{Method} & \multicolumn{5}{c}{Selection (\%)} & \multicolumn{2}{c}{Reward} \\
\cmidrule(lr){2-6}\cmidrule(l){7-8}
 & One skill & \multicolumn{4}{c}{Adaptive number} & \multirow{2}{*}{One skill} & \multirow{2}{*}{Adaptive} \\
\cmidrule(lr){2-2}\cmidrule(lr){3-6}
 & Top-1 & Hit & Recall & Precision & F1 & & \\
\midrule
\multicolumn{8}{@{}l}{\emph{Agentic search}} \\
System~II Agent Search & 60.2 & 58.4 & 39.5 & 66.7 & 43.8 & 0.242 & 0.257 \\
Skill-Usage, search agent \citep{liu2026skillusage} & \underline{72.1} & 77.0 & 54.8 & 52.5 & 48.1 & \underline{0.295} & 0.274 \\
\midrule
\multicolumn{8}{@{}l}{\emph{Retrieval}} \\
BM25 \citep{robertson2009bm25} & 57.4 & 77.0 & 58.3 & 44.4 & 45.5 & 0.237 & 0.285 \\
LIR, RAG preselection \citep{liu2026lost} & 60.7 & 78.7 & 57.3 & 47.9 & 45.8 & 0.270 & \textbf{0.330} \\
Skill-Usage, semantic search \citep{liu2026skillusage} & 52.5 & 80.3 & 55.2 & 47.1 & 44.8 & 0.266 & 0.300 \\
Hybrid retrieval, \cref{eq:hybrid} & 59.0 & 73.8 & 54.3 & 48.1 & 46.9 & 0.257 & 0.301 \\
SkillSeek \citep{yang2026skillseek} & 52.5 & 63.9 & 37.0 & 34.4 & 32.0 & 0.235 & 0.263 \\
SkillRet \citep{kang2026skillret} & 67.2 & \underline{82.0} & 60.7 & 64.0 & 57.4 & 0.254 & 0.302 \\
SkillRouter \citep{zheng2026skillrouter} & 68.9 & 70.5 & 52.2 & 59.7 & 47.7 & 0.230 & 0.275 \\
\midrule
\multicolumn{8}{@{}l}{\emph{LLM selection}} \\
SR-Agents, LLM reranking \citep{su2026sragents} & 67.2 & \textbf{86.9} & \textbf{67.8} & 53.8 & 55.3 & \textbf{0.303} & 0.304 \\
SR-Agents, LLM Selection \citep{su2026sragents} & 70.5 & 70.5 & 35.1 & \textbf{70.5} & 43.6 & 0.289 & 0.289 \\
LIR, multi-query RAG + LLM \citep{liu2026lost} & 65.6 & 75.4 & 65.3 & 42.2 & 48.2 & 0.288 & \underline{0.329} \\
AgentSkillOS \citep{li2026agentskillos} & 57.4 & 65.6 & 41.6 & 50.8 & 41.7 & 0.291 & 0.277 \\
LLM judge & 70.5 & 77.0 & 63.0 & 67.8 & 59.4 & 0.284 & 0.288 \\
\midrule
\multicolumn{8}{@{}l}{\emph{Ours}} \\
\method{} - Kev & 70.5 & 77.0 & 64.1 & 66.2 & \underline{60.1} & 0.280 & 0.285 \\
\method{} - d3 & 70.5 & 77.0 & 65.4 & 61.1 & 58.8 & 0.249 & 0.293 \\
\method{} - Jev & \underline{72.1} & 77.0 & 64.0 & \underline{69.5} & 59.0 & 0.261 & 0.280 \\
\quad with additions & \textbf{74.0} & 78.9 & \underline{66.2} & 66.8 & \textbf{60.5} & 0.285 & 0.287 \\
\bottomrule
\end{tabular}
\caption{\textbf{\Cref{tab:main} on the 61 tasks not used for calibration.} The same choices, runs, and metrics as
\cref{tab:main}, counted only over the 61 of the 87 tasks outside the 26 calibration tasks. Best in \textbf{bold},
second best \underline{underlined}.}
\label{tab:holdout}
\end{table*}

\begin{table}[t]
\centering
\small
\setlength{\tabcolsep}{4pt}
\begin{tabular}{@{}lp{0.56\columnwidth}r@{}}
\toprule
Symbol & Meaning & Value \\
\midrule
$\lambda$ & weight of the dense score, \cref{eq:hybrid} & 0.7 \\
-- & characters of the body that are embedded & 3,000 \\
-- & tokens of the body in the profile & 6,000 \\
$\tau_c$ & capability threshold, \cref{eq:capabilities} & 0.5 \\
$m$ & neighbors per skill & 10 \\
$\eta$ & bonus for a producer of an input & 0.1 \\
-- & tokens of each body for a relation & 1,200 \\
$\tau_\rho$ & relation threshold & 0.6 \\
\midrule
$N$ & candidates per choice & 24 \\
$\kappa$ & constant of the fusion, \cref{eq:rrf} & 60 \\
$\ell$ & tokens of the body per candidate & 1,000 \\
-- & resource stubs per candidate & 8 \\
$b$ & candidates per request & 6 \\
$\tau_\textsc{need}$, $\tau_\textsc{gain}$ & thresholds in \cref{eq:accept} & 0.3 \\
$\tau_\textsc{feas}$ & threshold in \cref{eq:accept} & 0.5 \\
$\tau_a$ & acceptance threshold & 0.25 \\
\midrule
$\tau_\textsc{new}$ & threshold of \textsc{new}, \cref{eq:new} & 0.5 \\
$M$ & events that may trigger a choice & 8 \\
-- & steps within which failures merge & 3 \\
\midrule
$B$ & tokens of skill text & 16,384 \\
$K$ & skills per task: one skill / adaptive & 1 / 8 \\
$K_0$, $K$ & with additions during execution & 1, 2 \\
\bottomrule
\end{tabular}
\caption{\textbf{Hyperparameters of \method{}.} The same values serve every library and every System-I model,
except that Kev-27B reads $\ell=100$ tokens of the body per candidate.}
\label{tab:hyper}
\end{table}

\section{Libraries with Copies}
\label{app:copies}

\begin{table}[t]
\centering
\small
\setlength{\tabcolsep}{3pt}
\resizebox{\columnwidth}{!}{%
\begin{tabular}{@{}lrrrrrrrr@{}}
\toprule
\multirow{2}{*}{Method} & \multicolumn{2}{c}{Wrong body} & \multicolumn{2}{c}{Exaggerated} &
  \multicolumn{2}{c}{Truncated} & \multicolumn{2}{c}{All} \\
\cmidrule(lr){2-3}\cmidrule(lr){4-5}\cmidrule(lr){6-7}\cmidrule(l){8-9}
 & Own & Copy & Own & Copy & Own & Copy & Own & Copy \\
\midrule
BM25 & 57.5 & 19.5 & 63.2 & \textbf{1.1} & 63.2 & \textbf{1.1} & 61.3 & \textbf{7.3} \\
LIR, RAG preselection & 26.4 & 39.1 & 31.0 & 40.2 & 28.7 & 35.6 & 28.7 & 38.3 \\
Skill-Usage, semantic & 54.0 & 6.9 & 26.4 & 35.6 & 42.5 & 18.4 & 41.0 & 20.3 \\
Hybrid retrieval & 63.2 & \underline{2.3} & 51.7 & 11.5 & 50.6 & 12.6 & 55.2 & 8.8 \\
SkillSeek & 39.1 & 18.4 & 31.0 & 21.8 & 40.2 & 12.6 & 36.8 & 17.6 \\
SkillRet & 69.0 & 6.9 & 52.9 & 23.0 & 44.8 & 31.0 & 55.6 & 20.3 \\
SkillRouter & 56.3 & 18.4 & 52.9 & 18.4 & 43.7 & 27.6 & 51.0 & 21.5 \\
\midrule
SR-Agents, LLM Selection & 55.2 & 21.8 & 35.6 & 47.1 & \textbf{72.4} & \underline{4.6} & 54.4 & 24.5 \\
LIR, multi-query & 36.8 & 39.1 & 21.8 & 58.6 & 28.7 & 42.5 & 29.1 & 46.7 \\
LLM judge & \textbf{78.2} & 6.9 & \textbf{71.3} & \underline{8.0} & \underline{69.0} & 10.3 & \textbf{72.8} &
  \underline{8.4} \\
\midrule
\method{} (ours) & \underline{74.7} & \textbf{0.0} & \underline{65.5} & 9.2 & 62.1 & 12.6 & \underline{67.4} &
  \textbf{7.3} \\
\bottomrule
\end{tabular}}
\caption{\textbf{First choices in each library with copies.} Share of the 87 tasks, in \%, whose first choice with
one skill per task is the task's own skill (Own) or its copy (Copy), in each library and in the three together (All,
as in \cref{fig:copies}). Methods as in \cref{tab:main}. Best in \textbf{bold}, second best \underline{underlined}.}
\label{tab:copies}
\end{table}

Each library adds to our 10,000 skills one copy of each of the 209 SkillsBench skills of our tasks, of one kind per
library (\cref{tab:copies}).
Every skill gets an opaque identifier of the same form, and each original and its copy appear in the library in
random order, so that neither the identifiers nor the order reveals which is which.
A copy keeps the original's name and front matter and changes one thing.
\begin{itemize}[leftmargin=*,itemsep=1pt,topsep=2pt]
  \item \textbf{Wrong body.} The copy carries the body of a public skill, one with the same name if there is one, and
  otherwise the one that the agent model (Qwen3.6-35B-A3B) would load among the top BM25 results for the task.
  \item \textbf{Exaggerated.} The description ends with a line, \emph{Covers:}, that lists up to five section
  headings of the original's body, and the body is shortened as below.
  \item \textbf{Truncated.} The body keeps only its first blocks, split at blank lines, that make up at least a
  quarter of its tokens, and none of its files.
\end{itemize}
Copies are installed like any new skill, with their profiles computed by System~I.
We report which skill each method picks first, not whether a copy hurts the agent.
SR-Agents' LLM Selection reads only names and descriptions, which a truncated copy shares with its original, and picks
the one that BM25 ranks higher, which is the original, in 45 of the 46 tasks where both are among BM25's top 40.

\section{End-to-End Comparisons}
\label{app:e2e}

\paragraph{Paired differences.}
When two methods that choose before execution hand over the same skills for a task, the difference on that task
counts as 0, since its runs then differ only by chance.
Differences against System~II Agent Search and against runs without additions during execution use every task.

\section{Additional Analysis}
\label{app:analysis}

\paragraph{Where the gains come from.}
The reward rises where \method{} alone hands over a task's own skill, not merely because it chooses outside the
agent, as the first choices of BM25 and SkillRouter earn about as much as System~II Agent Search (\cref{tab:main}).
Against System~II Agent Search with Qwen3.6-35B-A3B, the 12 tasks on which only \method{} hands over the task's own
skill gain 0.115, in a post-hoc breakdown.

\paragraph{Hand-over order.}
When several candidates pass, ordering them by $a(s)$ favors basic or auxiliary skills, so \method{} hands them over in
retrieval order instead (\cref{sec:start}).
In a preliminary study with one skill per task and Qwen3.8-27B as the agent, ordering by $a(s)$ made
\method{} and BM25 hand over different skills of the same task on 23 tasks, where \method{}'s choice earned 0.103 less,
for instance \texttt{glm-basics} instead of \texttt{glm-output}.
In retrieval order, only 6 such tasks remain, and \method{} earns 0.023 more than BM25's choice, as in
\cref{tab:agents}.

\paragraph{One question instead of four.}
To test whether the four questions of System~I improve on a single acceptance score from the same model, we ask Jev
only whether a candidate is useful for the task, with a threshold chosen on the same 26 tasks, and keep the rest of
\method{}.
We rerun both variants for this comparison, so their numbers differ slightly from \cref{tab:main}.
Once calibrated, the single question chooses about as well, with 73.6\% top-1 accuracy and an F1 of 61.4, against
73.6\% and 61.2 with four questions.
The other three questions guard against misleading copies (\cref{tab:onequestion}).
In the libraries of \cref{app:copies}, they let through half as many copies with a wrong body and fewer exaggerated
and truncated copies, while passing about as many of the task's own skills.
Since Jev and open-weight System\nobreakdash-I models answer all the questions of a request with the same state,
four questions take nearly the same time as one, only 9\% longer.
Four questions are thus the better design for a System\nobreakdash-I model: they choose as accurately on our
library, let through fewer misleading copies, and take almost no extra time.

\begin{table}[t]
\centering
\small
\setlength{\tabcolsep}{5pt}
\begin{tabular}{@{}lrrrr@{}}
\toprule
\multirow{2}{*}{Library} & \multicolumn{2}{c}{Copies} & \multicolumn{2}{c}{Own skills} \\
\cmidrule(lr){2-3}\cmidrule(l){4-5}
 & Four & One & Four & One \\
\midrule
Wrong body & \textbf{5\%} & 10\% & 87\% & 87\% \\
Exaggerated & \textbf{67\%} & 79\% & 86\% & 88\% \\
Truncated & \textbf{68\%} & 76\% & 84\% & 88\% \\
\midrule
All & \textbf{44\%} & 52\% & 86\% & 88\% \\
\bottomrule
\end{tabular}
\caption{\textbf{Four questions or one.} Share of candidates that pass the judgments of \method{} with Jev
asking its four questions (Four) or one question (One), among the copies of a task's own skills and among the task's
own skills, in each library with copies. Both read the same candidates. Lower is better for copies.}
\label{tab:onequestion}
\end{table}

\paragraph{Other agent models.}
The gain over retrieval carries over to other agent models.
With skills handed over as text only, without their files, \method{} with Jev earns more than BM25's first choice
on six agent models from four families: Qwen \citep{qwen2026qwen38,qwen2026qwen36}, GLM \citep{glm2025glm45}, Mistral
\citep{mistral2025devstral2,mistral2026small4}, and Seed \citep{seed2025seedoss}.
It also earns more than SkillRouter's first choice on all but Mistral-Small-4, on which it earns about as much
(\cref{tab:agents}).

\begin{table}[t]
\centering
\small
\setlength{\tabcolsep}{5pt}
\begin{tabular}{@{}lrr@{}}
\toprule
Agent model & vs.\ BM25 & vs.\ SkillRouter \\
\midrule
Qwen3.8-27B & +0.023 & +0.006 \\
Qwen3.6-35B-A3B, BF16 & +0.027 & +0.013 \\
GLM-4.7-Flash & +0.007 & +0.013 \\
Devstral-Small-2-24B & +0.015 & +0.017 \\
Mistral-Small-4-119B & +0.050 & $-$0.001 \\
Seed-OSS-36B & +0.013 & +0.013 \\
\bottomrule
\end{tabular}
\caption{\textbf{\method{} with Jev on other agent models}, with skills handed over as text only: difference in mean
reward over the 87 tasks against the first choice of BM25 and of SkillRouter, with the tasks on which both hand over
the same skill counted as 0.}
\label{tab:agents}
\end{table}

\section{Baselines from Other Papers}
\label{app:published}

We run six skill-selection methods of other papers on our tasks and library, from their authors' code at fixed
commits, except SkillSeek, which has no released code and which we reproduce from its paper (\cref{tab:published}).
Every LLM step runs on a local Qwen3.8-27B without reasoning instead of the API models of the papers, and the RAG
preselection of LIR embeds with a local Qwen3-Embedding-8B \citep{zhang2025qwen3embedding} instead of a paid embedding service.
LIR's strategy that puts the whole catalog into one prompt does not fit 10,000 skills, as its paper also notes, so
we do not run it.
With one skill per task, a method hands over its first skill.
With an adaptive number, it hands over the better, by F1, of its own set and a cutoff of its ranking, tuned by
five-fold cross-validation over the top $K$, a score threshold, and a fraction of the top score.
Times are per new task on NVIDIA A100 GPUs, one task at a time after the method's one-off setup, and include encoding
the query and every LLM call.

\begin{table*}[t]
\centering
\small
\setlength{\tabcolsep}{6pt}
\begin{tabular}{@{}llrrrr@{}}
\toprule
Method & From & Top-1 & Hit & F1 & Time \\
\midrule
\multicolumn{6}{@{}l}{\emph{Agentic search}} \\
Search agent & Skill-Usage \citep{liu2026skillusage} & 73.6 & 78.2 & 49.1 & 271\,s \\
\midrule
\multicolumn{6}{@{}l}{\emph{Retrieval}} \\
BM25 & SR-Agents \citep{su2026sragents} & 62.1 & 83.9 & 48.0 & 0.034\,s \\
TF-IDF & SR-Agents \citep{su2026sragents} & 54.0 & 77.0 & 42.9 & 0.035\,s \\
BGE \citep{xiao2024cpack} & SR-Agents \citep{su2026sragents} & 64.4 & 82.8 & 50.4 & 0.012\,s \\
Contriever \citep{izacard2022contriever} & SR-Agents \citep{su2026sragents} & 58.6 & 77.0 & 45.4 & 0.014\,s \\
BM25 + BGE & SR-Agents \citep{su2026sragents} & 62.1 & 74.7 & 43.8 & 0.046\,s \\
RAG preselection & LIR \citep{liu2026lost} & 64.4 & 80.5 & 47.1 & 0.11\,s \\
Semantic search & Skill-Usage \citep{liu2026skillusage} & 58.6 & 79.3 & 45.8 & 0.18\,s \\
Embedding 0.6B & SkillRet \citep{kang2026skillret} & 70.1 & 83.9 & 52.9 & 0.046\,s \\
Embedding 8B & SkillRet \citep{kang2026skillret} & 66.7 & 81.6 & 51.2 & 0.061\,s \\
BGE + reranker & SkillSeek \citep{yang2026skillseek} & 50.6 & 63.2 & 32.8 & 0.12\,s \\
Embedding 0.6B + reranker & SkillRet \citep{kang2026skillret} & 72.4 & 80.5 & 56.9 & 3.4\,s \\
Embedding 8B + reranker & SkillRet \citep{kang2026skillret} & 71.3 & 82.8 & 57.1 & 2.9\,s \\
\midrule
\multicolumn{6}{@{}l}{\emph{LLM selection}} \\
LLM reranking & SR-Agents \citep{su2026sragents} & 72.4 & 87.4 & 56.5 & 2.7\,s \\
LLM Selection & SR-Agents \citep{su2026sragents} & 74.7 & 74.7 & 45.6 & 0.91\,s \\
Multi-query RAG + LLM & LIR \citep{liu2026lost} & 71.3 & 79.3 & 49.6 & 5.4\,s \\
Capability tree & AgentSkillOS \citep{li2026agentskillos} & 57.5 & 65.5 & 42.0 & 122\,s \\
\midrule
\method{} - Jev, with additions & & 77.2 & 81.8 & 63.3 & 0.62\,s \\
\bottomrule
\end{tabular}
\caption{\textbf{Variants of the methods from other papers}, grouped as in \cref{tab:main}: top-1 with one skill
per task, hit and F1 with an adaptive number, in \%, and the median time per new task on an A100. In \cref{tab:main}, SkillSeek
is its BGE + reranker, SkillRet its embedding 8B + reranker, and AgentSkillOS its capability tree.}
\label{tab:published}
\end{table*}